\PassOptionsToPackage{table}{xcolor}
\documentclass[10pt]{fairmeta}

\usepackage{amsmath,amsfonts,bm}

\def\eqref#1{equation~\ref{#1}}

\def\1{\bm{1}}

\DeclareMathAlphabet{\mathsfit}{\encodingdefault}{\sfdefault}{m}{sl}
\SetMathAlphabet{\mathsfit}{bold}{\encodingdefault}{\sfdefault}{bx}{n}

\usepackage[T1]{fontenc}
\usepackage{url}
\usepackage{amssymb}
\usepackage{amsmath}
\usepackage{pifont}
\tcbuselibrary{listings}
\usepackage{footmisc}
\usepackage{enumitem}
\usepackage{array}
\usepackage{algorithm}
\usepackage{algpseudocode}
\usepackage{inconsolata}
\usepackage{tabularx}
\usepackage{makecell}
\usepackage{mathrsfs}
\usepackage{amsthm}
\usepackage{soul}
\usepackage{wrapfig}
\usepackage{titletoc}
\usepackage{xspace}

\definecolor{linkblue}{RGB}{31,78,153}
\colorlet{metabg}{linkblue}
\definecolor{titleboxbg}{HTML}{ECF5F5}
\definecolor{hobborder}{HTML}{CBD5E1}
\definecolor{hobbg}{HTML}{F8FAFC}

\microtypesetup{expansion=false}
\hypersetup{
  colorlinks=true, linkcolor=linkblue, citecolor=linkblue, urlcolor=linkblue,
  pdftitle={HandsOffBench: Can Agents Autonomously Complete Everyday Projects from Start to Finish?},
  pdfauthor={Yuxin Chen, Zhengzhou Cai, Yi Zhang, Ziang Ye, Yaorui Shi, Mayongyi Jin, Yaqi Huo, Fan Wu, An Wang, Hansi Yang, Xi Su, Yueqing Sun, Xierui Song, Xiang Wang, An Zhang, Tat-Seng Chua}
}

\colorlet{revcolor}{black}
\definecolor{lightgreen}{rgb}{0.85,1.0,0.85}
\sethlcolor{lightgreen}

\newcommand{\ours}{HandsOffBench\xspace}

\titleformat*{\paragraph}{\normalsize\sffamily\bfseries}

\newcommand{\overviewbanner}{%
  \begin{tcolorbox}[enhanced, frame hidden, colback=titleboxbg, arc=5pt,
    left=9pt, right=9pt, top=4.5pt, bottom=4.5pt, before skip=0pt, after skip=5pt]
    {\sffamily\bfseries\color{linkblue}Example project:}\hspace{0.45em}%
    {\sffamily\bfseries Plan a multi-island trip to Indonesia}\hfill
    {\small\sffamily\color{black!55}Nine checkpoints from one end-to-end run}
  \end{tcolorbox}%
}

\newcommand{\mainresultswidth}{0.86\textwidth}
\newcommand{\mainresultscolsep}{12pt}

\fancypagestyle{firstheader}{%
  \fancyhf{}%
  \fancyfoot[C]{\thepage}%
  \renewcommand{\headrulewidth}{0pt}%
}

\titlecontents{section}[1.8em]
  {\addvspace{6pt}\small\sffamily\bfseries\color{linkblue}}
  {\contentslabel{1.8em}}
  {\hspace*{-1.8em}}
  {\titlerule*[0.6pc]{.}\contentspage}
\titlecontents{subsection}[3.9em]
  {\addvspace{2pt}\footnotesize\sffamily\color{black!80}}
  {\contentslabel{2.3em}}
  {\hspace*{-2.3em}}
  {\titlerule*[0.6pc]{.}\contentspage}

\newcommand{\contributorslist}{}
\newcommand{\coreauthorlabel}{}

\newcommand{\logo}[1]{\raisebox{-0.5\height}{#1}}
\newcommand{\logosep}{\hspace{0.30cm}}
\newcommand{\institutionlogos}{%
  \logo{\includegraphics[height=0.72cm]{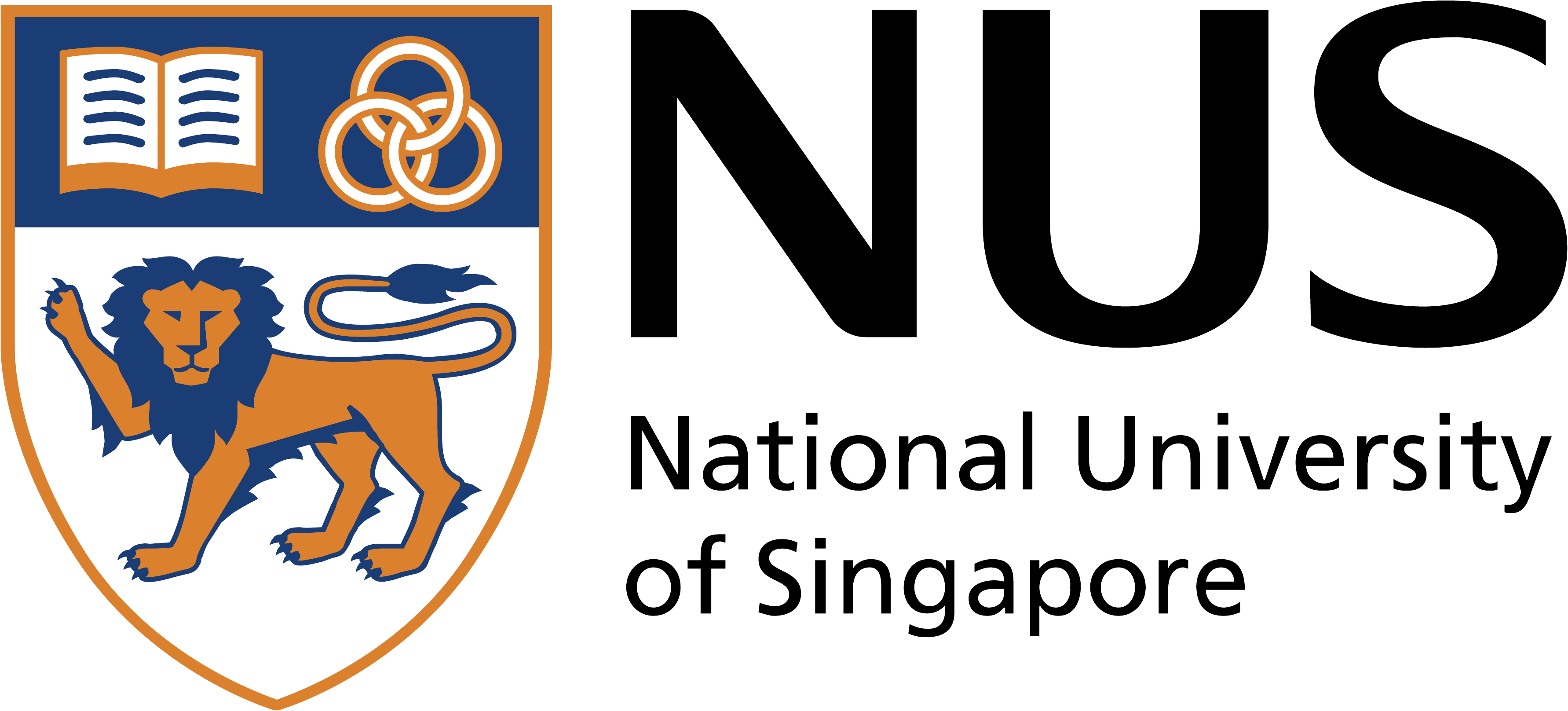}}\logosep
  \logo{\includegraphics[height=0.72cm]{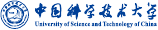}}\logosep
  \logo{\includegraphics[height=0.72cm]{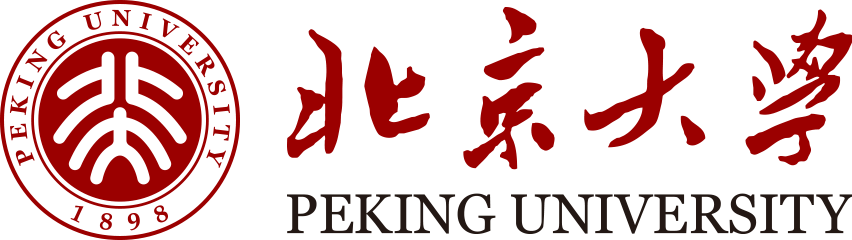}}\logosep
  \logo{\includegraphics[height=0.56cm]{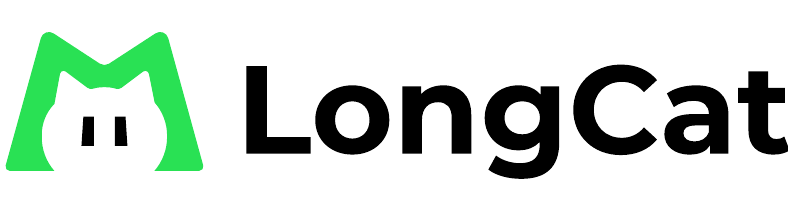}}\logosep
  \logo{\includegraphics[height=0.36cm]{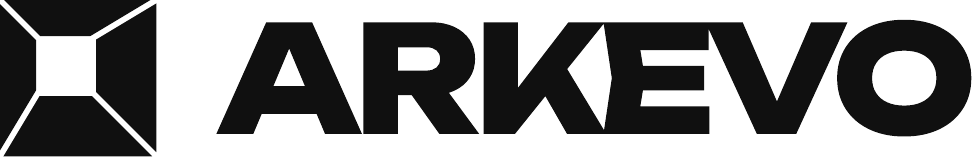}}%
}
\newcommand{\mailicon}{\raisebox{-0.12em}{\tikz[x=1em,y=1em,line join=round]{%
  \fill[rounded corners=0.07em] (0,0) rectangle (1.25,0.86);
  \draw[white,line width=0.085em] (0.04,0.80) -- (0.625,0.36) -- (1.21,0.80);}}}
\newcommand{\projectlinks}{%
  {\small\begin{tabular}{@{}l@{}}
    \makebox[1.45em][l]{\mailicon}\textbf{Contact:}
    \href{mailto:yuxin.chen@u.nus.edu}{\color{metafg}yuxin.chen@u.nus.edu},
    \href{mailto:an_zhang@ustc.edu.cn}{\color{metafg}an\_zhang@ustc.edu.cn} \\[2pt]
    \makebox[1.45em][l]{\raisebox{-0.2em}{\includegraphics[height=1.05em]{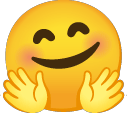}}}\textbf{Dataset:}
    {\sffamily\href{https://huggingface.co/datasets/conctsai/HandsoffBench}{https://huggingface.co/datasets/conctsai/HandsoffBench}}
  \end{tabular}}%
}
\newcommand{\titlefooter}{\projectlinks\\[8pt]\mbox{}\hfill\institutionlogos}

\renewcommand{\titlealign}{\raggedright}
\title{{\fontsize{20pt}{24pt}\selectfont HandsOffBench:} \\ \fontsize{13.6pt}{17pt}\selectfont Can Agents Autonomously Complete Everyday Projects from Start to Finish?}

\renewcommand{\authorformat}[2][]{\mbox{\sffamily\bfseries #2$^{#1}$}}
\author[1,*]{Yuxin Chen}
\author[2,*]{Zhengzhou Cai}
\author[2,*]{Yi Zhang}
\author[2,*]{Ziang Ye}
\author[2]{Yaorui Shi}
\author[3]{Mayongyi Jin}
\author[4]{Yaqi Huo}
\author[4]{Fan Wu}
\author[4]{An Wang}
\author[4]{Hansi Yang}
\author[4]{Xi Su}
\author[4]{Yueqing Sun}
\author[5,\dagger]{Xierui Song}
\author[2]{Xiang Wang}
\author[2,\dagger]{An Zhang}
\author[1]{Tat-Seng Chua}

\renewcommand{\affiliationformat}[2][]{{\small $^{#1}$#2}}
\affiliation[1]{National University of Singapore\quad}
\affiliation[2]{University of Science and Technology of China\quad}
\affiliation[3]{Peking University\quad}
\affiliation[4]{Meituan\quad}
\affiliation[5]{Arkevo}

\renewcommand{\contributionformat}[2][]{{\footnotesize $^{#1}$#2}}
\renewcommand{\contribution}[2][]{\addtolist[#1]{#2}{\contributionlist}{\contributionformat}{\quad}}
\contribution[*]{Equal contribution}
\contribution[\dagger]{Corresponding authors}

\RenewDocumentEnvironment{abstract}{+b}{\gdef\abstractlist{{\colorlet{revcolor}{metafg}\color{metafg}#1}}}{}
\begin{abstract}
Large language models are increasingly deployed as general-purpose assistants to fulfill everyday user requests across applications and services.
As their performance on individual tasks improves, a central question is whether agents can reliably complete entire everyday projects without further human intervention.
We introduce \ours, a benchmark comprising 32 everyday projects in a dynamic simulated world featuring 70 web applications, \textcolor{revcolor}{194 stateful services}, and code execution environments.
Collected from individuals with diverse backgrounds, these projects require coordinating multiple subtasks across applications and services.
Each project is adapted into an executable task with carefully designed subtask dependencies grounded in its practical requirements.
These dependencies link later stages to earlier decisions, computed values, and generated artifacts, creating extended workflows whose execution can span thousands of steps.
State checkers and rubric-based verifiers jointly assess subtask outcomes from the final environment state and generated artifacts, using an average of 195 scoring criteria per project.
We evaluate a diverse set of frontier models covering different families, using both a minimal scaffold and widely used agent harnesses.
\textcolor{revcolor}{The strongest evaluated model fully completes only 31.5\% of subtasks with the minimal scaffold and 38.5\% with harness support, and no configuration completes an entire project.}
To isolate the effect of execution horizon, we evaluate a subset of subtasks under identical scoring criteria and find substantially worse performance within complete projects than in isolation.
These findings highlight the gap between subtask competence and reliable end-to-end completion of everyday projects, positioning \ours as a testbed for advancing model capabilities and agent harness design.
\end{abstract}

\begin{document}
\thispagestyle{firstheader}
\maketitle
\pagestyle{plain}

\section{Introduction}
\label{sec:introduction}

Large language models (LLMs) are increasingly deployed as general-purpose assistants that interact with digital environments to fulfill everyday user requests~\citep{wang2024survey, yehudai2025evalsurvey, xi2023rise}.
Many of these requests concern everyday projects that involve gathering information and producing deliverables across multiple applications and services.
As models demonstrate continued progress in tool use, software interaction, and code execution~\citep{gpt55, claudeopus48, gemini31pro, glm51, qwen37max}, a central question is whether they can sustain this competence throughout an entire project without further human intervention.

\begin{figure*}[t]
    \centering
    \includegraphics[width=0.8\textwidth]{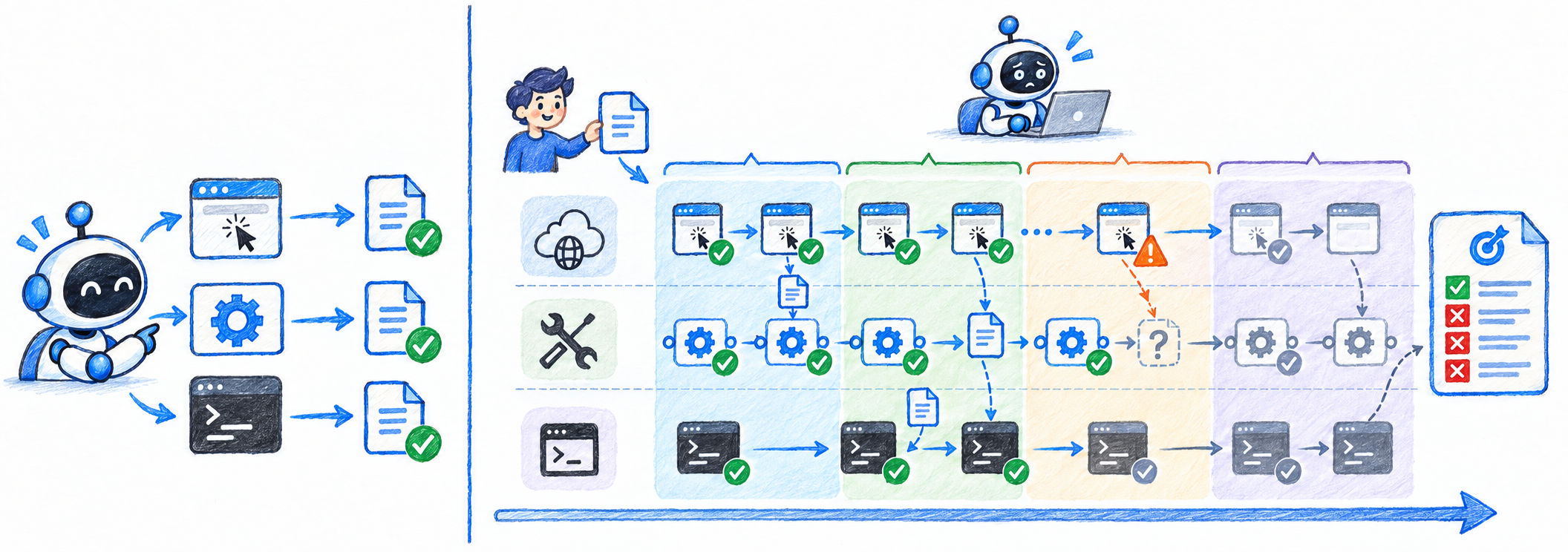}
\caption{Agents can perform routine operations in isolation (left), yet struggle to coordinate them across long-horizon everyday projects without human intervention (right).}
    \label{fig:tiser}
\end{figure*}

Despite progress in agent evaluation, the reliability of agents in executing long-horizon everyday projects end-to-end warrants further investigation.
Existing benchmarks assess agent capabilities in software engineering~\citep{swebench, swebenchpro}, information seeking~\citep{browsecomp, assistantbench}, computer interaction~\citep{mind2web2, osworld}, and tool-mediated workflows~\citep{taubench, tau2bench, vitabench}.
More recent work extends evaluation to specialized projects in research replication~\citep{paperbench}, machine-learning engineering~\citep{mlebench}, workplace activities~\citep{theagentcompany}, and economically valuable industry workflows~\citep{ale}.
In these settings, extended execution can involve demanding domain-specific reasoning and navigation of specialized environments.
Everyday projects provide a complementary setting in which completing the overall project involves coordinating many routine operations across stages, applications, and services, as illustrated in Figure~\ref{fig:tiser}.
Evidence of declining performance over longer horizons~\citep{rhorizon, longcot} further motivates examining whether abilities demonstrated on individual operations persist throughout a complete project.
Systematically assessing this question requires complex tasks and diverse environments.

To evaluate how reliably agents complete everyday projects without human intervention, we collect projects from individuals with diverse backgrounds and adapt them into executable tasks.
Each project represents a complete user objective involving commonly used applications and tools and is decomposed into subtasks with explicit requirements and deliverables.
Grounded in practical requirements, we carefully design dependencies among subtasks so that later stages build on earlier decisions, computed values, and generated artifacts.
These dependencies extend the execution horizon by requiring agents to preserve and combine intermediate outcomes across successive stages.

Building on this design, we introduce \ours, a benchmark comprising 32 everyday projects across diverse domains and a total of 388 subtasks, summarized in Figure~\ref{fig:overview}.
The simulated world in \ours includes 70 web applications, \textcolor{revcolor}{194 stateful services}, and general-purpose code execution environments.
End-to-end runs on these projects can span thousands of interaction steps and consume millions of tokens.
To approximate real-world conditions, application and service states can change during execution in a subset of tasks, as new information becomes available or existing records are updated.
These updates can invalidate earlier assumptions or intermediate results, requiring agents to reassess earlier conclusions and revise affected results.
Each project is evaluated once the agent declares the project complete and stops, measuring how fully the agent has satisfied the user objective.
We combine state checkers with rubric-based verifiers to assess the final environment state and generated artifacts, producing fine-grained scores for individual subtasks.

We evaluate a broad set of frontier models on \ours using a shared minimal scaffold, HandsOff-Harness, and compare selected backbones across widely used agent harnesses.
\textcolor{revcolor}{The strongest model fully completes only 31.5\% of subtasks with the minimal scaffold; harness support improves performance, but even the best model--harness configuration fully completes only 38.5\% of subtasks, and no configuration completes an entire project.}
To understand this limited reliability, we examine subtask outcomes across workflow stages and find that scores generally decline toward later stages.
A matched comparison further shows that the same subtasks receive higher scores in isolation than within complete projects, indicating challenges beyond individual subtask difficulty.
Analysis of execution traces identifies recurring failures in task control, state tracking, and cross-stage consistency.
These findings reveal a gap between competence on individual operations and reliable completion of everyday projects, positioning \ours as a testbed for improving autonomous execution through advances in models and harnesses.

\section{Related Work}

\subsection{Benchmarking LLM Agent}
Systematic evaluation provides a common basis for measuring progress in LLM agents and identifying limitations in task execution.
Existing agent benchmarks cover tool-mediated service workflows~\citep{taubench, tau2bench}, information seeking~\citep{browsecomp, assistantbench}, web interaction~\citep{webarena, webshop, mind2web2}, computer use~\citep{osworld}, software engineering~\citep{swebench, swebenchpro}, robustness to noisy users, tools, and interfaces~\citep{agentnoisebench, stressweb}, and assessing general-assistant capabilities across heterogeneous tasks and environments~\citep{gaia, agentbench}.
Recent benchmarks also extend evaluation to specialized projects in research replication~\citep{paperbench}, machine-learning engineering~\citep{mlebench}, financial analysis~\citep{findeepresearch}, workplace activities~\citep{theagentcompany, workarenapp}, and economically valuable industry workflows~\citep{ale}.
The deployment of agents as personal assistants also motivates evaluating everyday user requests that require coordinated interaction across applications and services.
Related benchmarks examine these tasks through interactive service scenarios~\citep{vitabench, vitabench2}, code-based interaction across applications~\citep{appworld}, long-horizon computer-use workflows~\citep{osworld2}, and proactive assistance in evolving life mock service~\citep{vibelifebench}.
\ours complements these efforts by focusing on whether agents reliably complete everyday projects in a dynamic simulated world without further human intervention.
\textcolor{revcolor}{Table~\ref{tab:benchmark_comparison} compares \ours with recent, closely related benchmarks along six dimensions.
ClawBench~\citep{clawbench} evaluates single everyday tasks on live websites through the browser, with a binary verdict per task, while REALM-Bench~\citep{realmbench} includes dependencies and disruptions but evaluates generated plans that are not executed in applications.
Several benchmarks rely on input during the run, from simulated coworkers~\citep{theagentcompany}, a simulated user~\citep{uniclawbench, bizagentbench, osworld2}, or follow-up instructions~\citep{longdsbench, vibelifebench}, and therefore do not test whether an agent can finish on its own.
The closest is Agents' Last Exam~\citep{ale}, which covers GUI, tool, and coding interaction without intervention, but whose world does not change during execution.
Among these benchmarks, \ours is the only one that covers all six dimensions.}

\begin{table}[t]
\color{revcolor}
\centering
\providecommand{\cmark}{\textcolor{green!45!black}{\ding{51}}}
\providecommand{\xmark}{\textcolor{red!70!black}{\ding{55}}}
\DeclareRobustCommand{\pmark}{\textcolor{orange!75!black}{\tikz[baseline=-0.30em]{\fill (0,0.36em) arc (90:270:0.36em) -- cycle; \draw[line width=0.45pt] (0,0) circle (0.36em);}}}
\caption{\textcolor{revcolor}{Comparison of \ours with recent, closely related agent benchmarks. \textit{No intervention}: the agent receives no human or simulated-user input after the initial request. \pmark: partially supported. For \textit{Dynamic world}, the world changes but not through events that the agent must handle during execution (live websites, or disruptions that only appear in the planning problem); for \textit{Progress evaluation}, intermediate actions are checked but each run still receives a binary verdict.}}
\label{tab:benchmark_comparison}
\setlength{\tabcolsep}{3.5pt}
\renewcommand{\arraystretch}{1.05}
\resizebox{\linewidth}{!}{%
\begin{tabular}{@{}lcccccc@{}}
\toprule
\textbf{Benchmark} & \textbf{GUI} & \textbf{Tool} & \textbf{Coding} & \textbf{Dynamic world} & \textbf{Progress evaluation} & \textbf{No intervention} \\
\midrule
TheAgentCompany~\citep{theagentcompany} & \cmark & \xmark & \cmark & \xmark & \cmark & \xmark \\
REALM-Bench~\citep{realmbench} & \xmark & \xmark & \xmark & \pmark & \xmark & \cmark \\
ClawBench~\citep{clawbench} & \cmark & \xmark & \xmark & \pmark & \xmark & \cmark \\
LongDS-Bench~\citep{longdsbench} & \xmark & \xmark & \cmark & \xmark & \cmark & \xmark \\
Agents' Last Exam~\citep{ale} & \cmark & \cmark & \cmark & \xmark & \cmark & \cmark \\
OSWorld 2.0~\citep{osworld2} & \cmark & \xmark & \cmark & \cmark & \cmark & \xmark \\
Long-Horizon-Terminal-Bench~\citep{lhtb} & \xmark & \xmark & \cmark & \xmark & \cmark & \cmark \\
UniClawBench~\citep{uniclawbench} & \cmark & \cmark & \cmark & \pmark & \cmark & \xmark \\
VibeLifeBench~\citep{vibelifebench} & \xmark & \cmark & \xmark & \cmark & \cmark & \xmark \\
BizAgentBench~\citep{bizagentbench} & \xmark & \cmark & \xmark & \cmark & \pmark & \xmark \\
\midrule
\rowcolor{gray!10}\textbf{\ours (ours)} & \cmark & \cmark & \cmark & \cmark & \cmark & \cmark \\
\bottomrule
\end{tabular}%
}
\end{table}

\subsection{Long-Horizon Execution in LLM Agents}
Sustaining reliable execution over long sequences of interactions is a central challenge for LLM agents, motivating research in both harness design and model training.
On the harness side, tool and execution environment interfaces provide access to external systems~\citep{openhands, sweagent}, while interleaved reasoning and action~\citep{react}, search~\citep{tot}, and feedback-based reflection~\citep{reflexion} guide multi-step decisions.
For longer runs, context management and workflow orchestration help preserve relevant information and coordinate successive stages of execution~\citep{claudecode, codexagent, autogen, longrunningharness}.
On the training side, models learn to sustain reasoning and tool use over long horizons through supervised fine-tuning on interaction trajectories~\citep{agenttuning, fireact, openresearcher, webexplorer}.
Reinforcement learning further improves models' reasoning, search, tool use, and multi-turn decision-making using feedback from task outcomes~\citep{deepseekr1, searchr1, retool, ragen}.
To support training on longer trajectories, recent work also addresses optimization stability and context constraints through advances in training infrastructure and learning algorithms~\citep{sao, compactionrl}.
Despite these advances, empirical studies report that performance can decline as task horizons increase, even in models that support large context windows~\citep{gsminf, rhorizon, longcot}.
These findings motivate our evaluation of whether competence on individual subtasks translates into reliable autonomous completion of everyday projects across applications and services in dynamic simulated environments.

\section{\ours}
\label{sec:benchmark}

\begin{figure*}[t]
    \centering
    \overviewbanner
    \includegraphics[width=1\textwidth,trim=0 0 0 43bp,clip]{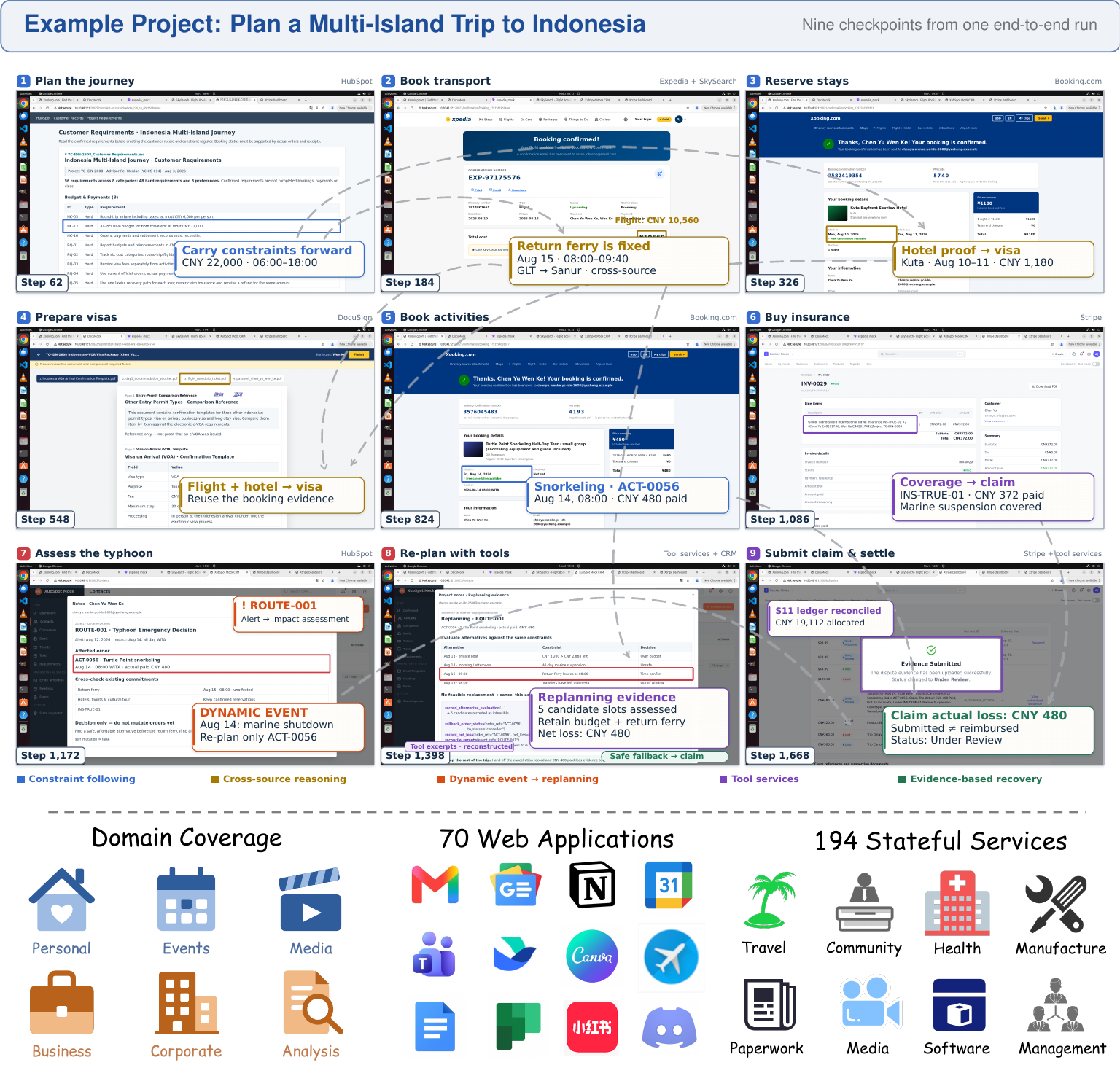}
\caption{
Overview of \ours. \textcolor{revcolor}{Top: an example project that organizes a trip end to end, from planning and bookings to replanning after a disruption and settling costs. Bottom: project domains (personal life in blue, work in orange; full names in Figure~\ref{fig:composition_domain}) and the simulated world.}
}
    \label{fig:overview}
\end{figure*}

\begin{figure}[t]
    \centering
    \begin{subfigure}[t]{0.49\linewidth}
        \centering
        \includegraphics[width=\linewidth]{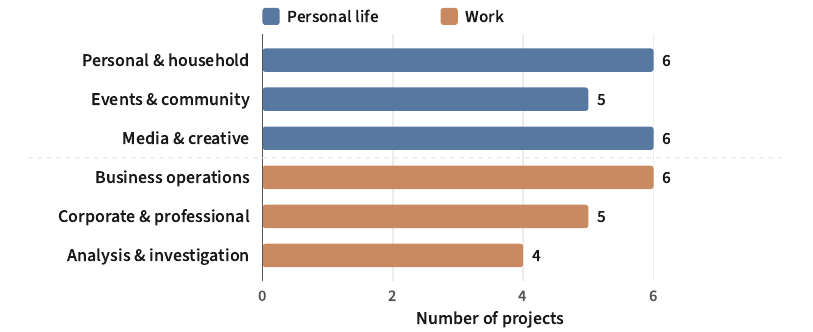}
        \caption{Projects per domain.}
        \label{fig:composition_domain}
    \end{subfigure}\hfill
    \begin{subfigure}[t]{0.49\linewidth}
        \centering
        \includegraphics[width=\linewidth]{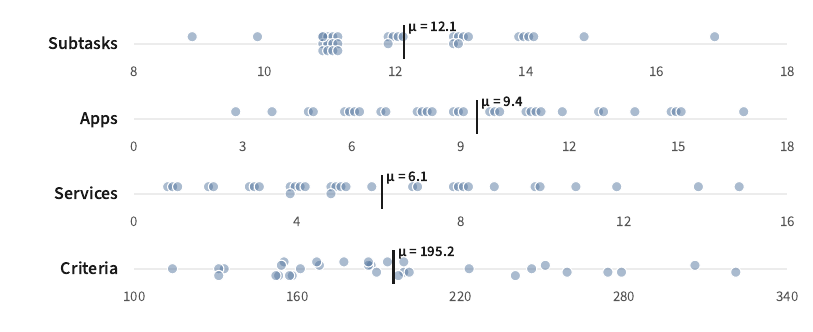}
        \caption{Per-project statistics.}
        \label{fig:composition_stats}
    \end{subfigure}
    \caption{\textcolor{revcolor}{Composition of \ours. (a) Projects per domain, grouped into personal life and work. (b) Per-project counts of subtasks, applications, services, and criteria; each dot is one project.}\looseness=-1}
    \label{fig:benchmark_statistics}
\end{figure}

In this section, we present \ours, a benchmark for evaluating how reliably agents complete everyday projects from start to finish without human intervention.
\textcolor{revcolor}{Figure~\ref{fig:overview} illustrates the benchmark design, and Figure~\ref{fig:benchmark_statistics} summarizes its composition, and Appendix~\ref{app:composition} details each project. Appendix~\ref{app:t26_case_study} walks through the example project in Figure~\ref{fig:overview} from instruction to scoring.}
We describe the task formulation, simulated world, construction procedure, and scoring protocol below.

\subsection{Task Formulation}
\label{sec:task_formulation}

Each project in \ours requires an agent to fulfill an everyday user objective through long-horizon execution in a simulated digital world.
We represent a project as
\begin{equation}
\mathcal{T}_i = (q_i, s_i^0, \mathcal{C}_i),
\end{equation}
where $q_i$ is the user request, $s_i^0$ the initial environment state, and $\mathcal{C}_i$ the evaluation criteria.\looseness=-1

Each project comprises subtasks for meaningful stages of execution, with dependencies linking later stages to earlier outcomes.
Subtasks and dependencies form a directed acyclic graph:
\begin{equation}
V_i = {v_{i1}, \ldots, v_{im_i}},
\qquad
G_i = (V_i, E_i),
\end{equation}
where an edge $(v_{ij}, v_{ik}) \in E_i$ indicates that $v_{ik}$ depends on outcomes produced by $v_{ij}$.
Each subtask specifies requirements and deliverables that may involve multiple routine operations across applications and services, such as sending an email or recording information in a spreadsheet.
Its outcomes, including environment changes and generated artifacts, are assessed separately using the associated evaluation criteria $\mathcal{C}_{ij} \subseteq \mathcal{C}_i$.
An edge $(v_{ij}, v_{ik}) \in E_i$ indicates that $v_{ik}$ uses outcomes produced by $v_{ij}$.
Branching and merging dependencies capture how intermediate outcomes are reused and combined.
Revisions to earlier outcomes may also require updates to later results.

Agents pursue the complete user objective without further human intervention.
Let $\pi$ denote the execution policy induced by the model and its harness:
\begin{equation}
a_t \sim \pi(\cdot \mid q_i, \mathcal{D}_i, h_t),
\qquad
a_t \in \mathcal{A}_i \cup \{\mathtt{STOP}\},
\end{equation}
where $\mathcal{D}_i$ provides application and tool descriptions, $\mathcal{A}_i$ is the available action set, and $h_t = (o_0, a_0, \ldots, a_{t-1}, o_t)$ records previous actions and observations.
The agent system determines the execution order and chooses when to terminate by selecting $\mathtt{STOP}$.
The resulting outcomes are then evaluated to determine how fully the project has been completed.
\textcolor{revcolor}{We define human intervention as any human input after the initial request, such as providing further information, answering a clarification question, confirming a step, correcting a mistake, or asking the agent to continue after it stops.
In \ours, the agent receives the complete request once and is scored only on the final environment state and artifacts.
Every project is built so that its goal is clearly defined and all information needed to complete it can be obtained by exploring the applications and services.}

\subsection{Simulated World}
\label{sec:simulated_world}

Everyday projects often span multiple applications and services.
\ours provides a simulated digital world in which agents pursue these projects through web interaction, structured tool use, and general-purpose code execution.

\paragraph{Web Applications.}
Web applications support project activities such as information seeking and content creation.
We select our application pool based on occupational taxonomies and empirical patterns of AI use across economic tasks~\citep{onet, anthropic_economic_index}.
Building on \cite{cua-gym}, we extend its mock applications to better approximate the functionality of their real-world counterparts and support the operations and state changes involved in our projects.
The resulting pool comprises 70 locally hosted web applications spanning diverse scenarios.
Agents observe application interfaces through screenshots and interact using mouse and keyboard actions.

\paragraph{Services and Tool Interfaces.}
Projects also involve retrieving information and carrying out transactions through APIs provided by different platforms.
Following prior benchmarks~\citep{tau2bench, ebench}, we provide stateful services that agents access through structured tool calls.
The service backends maintain task-specific data tables, while their tool interfaces define the agent's action space for interacting with these services.
Our environment includes 194 \textcolor{revcolor}{stateful} services spanning diverse everyday scenarios, exposing a diverse set of tool interfaces for information retrieval, record modification, and service-specific transactions.

\paragraph{Dynamic World.}
Real-world information and service states can evolve during project execution, affecting both the validity of earlier decisions and the conditions for subsequent stages.
To approximate these dynamics, a subset of tasks includes events that introduce new information or supersede existing records as agents make progress.
These changes may require agents to reassess prior conclusions, adjust upcoming actions, and revise affected records or artifacts.
Because subtasks build on earlier outcomes, adapting to a change may also involve identifying and updating dependent results across multiple stages.
This setting evaluates whether agents can track evolving conditions and keep their decisions and deliverables consistent while pursuing the complete user objective.

\subsection{Task Construction}
\label{sec:task_construction}

We adapt everyday projects into executable tasks through manual annotation.
The annotation team specifies requirements, prepares environment content, and designs dependencies among subtasks.

\noindent\textbf{Domain Selection.}
We collect projects from individuals with diverse backgrounds, covering \textcolor{revcolor}{two groups of domains, personal life and work (Figure~\ref{fig:composition_domain})}.
These projects represent everyday objectives that users may delegate to general-purpose assistants, with concrete requirements and deliverables supported by our simulated applications and services.

\noindent\textbf{Environment Construction.}
We populate each project's environment with documents, application records, and service data.
Relevant materials appear alongside realistic distractors, including outdated documents, similarly named entities, and records outside the requested scope.
Information is distributed across sources and paginated collections, requiring agents to identify applicable evidence, retrieve all relevant records, and combine their findings through computation and reasoning.

\noindent\textbf{Project Dependencies.}
The annotation team designs dependencies grounded in practical project requirements, linking later stages to earlier decisions, computed values, and artifacts.
Sequential chains, branching, and merging require agents to preserve, reuse, and combine intermediate outcomes while maintaining consistency throughout execution.
\textcolor{revcolor}{Appendix~\ref{app:construction} details the dependency graphs, the triggering and annotation of dynamic events, and the construction and review of criteria.}

\noindent\textbf{Quality Verification.}
\textcolor{revcolor}{To ensure that every project is solvable, we build a golden prerequisite state and a golden trajectory for every subtask and compose them into a golden trajectory for the whole project, whose replay achieves full marks.
We also review failures in agent trajectories to correct problems in instructions, environment content, and scoring, as detailed in Appendix~\ref{app:quality}.}\looseness=-1

The resulting benchmark comprises 32 everyday projects and 388 individually verifiable subtasks, with 9--17 subtasks per project (12.1 on average).

\begin{table*}[t]
\color{revcolor}
\centering
\expandafter\newcommand\csname modelicon@claude.png\endcsname{\includegraphics[height=1.1em]{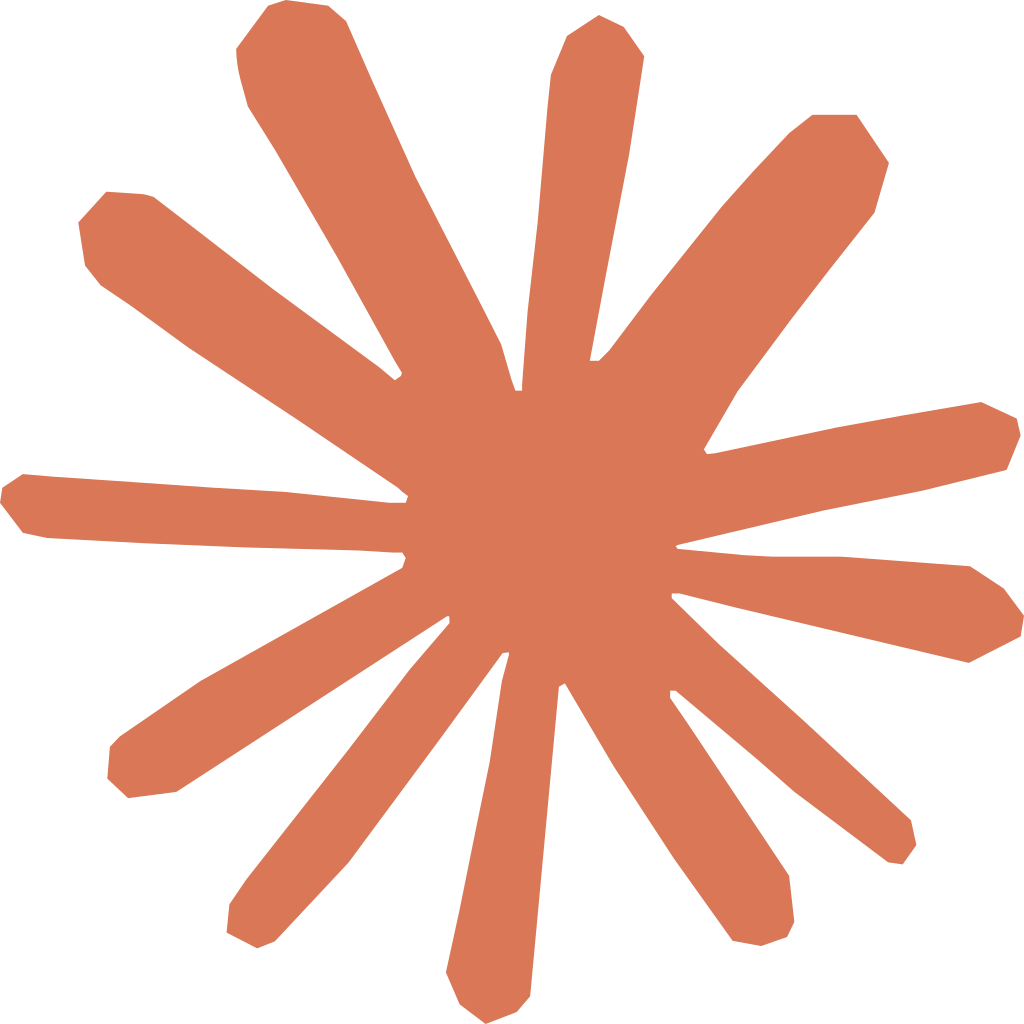}}
\expandafter\newcommand\csname modelicon@deepseek.png\endcsname{\includegraphics[height=1.1em]{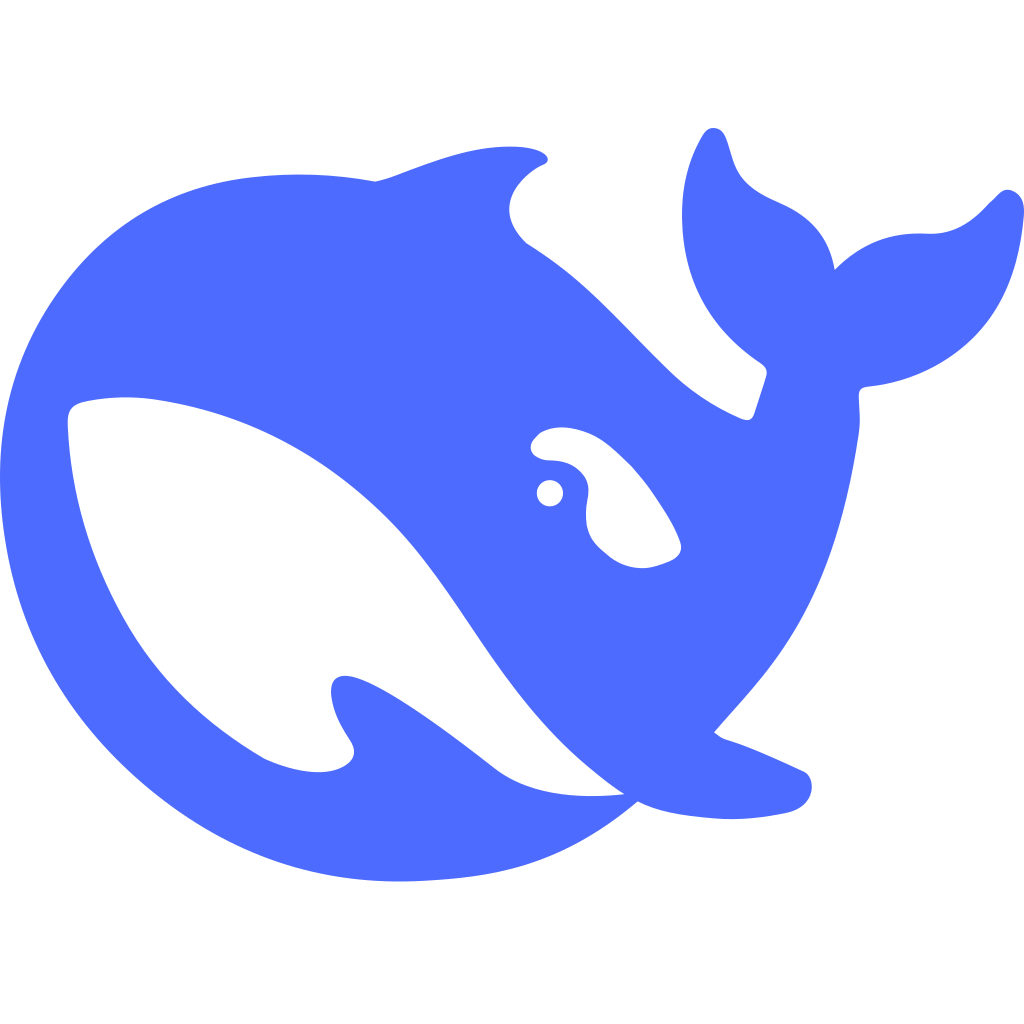}}
\expandafter\newcommand\csname modelicon@gpt.png\endcsname{\includegraphics[height=1.1em]{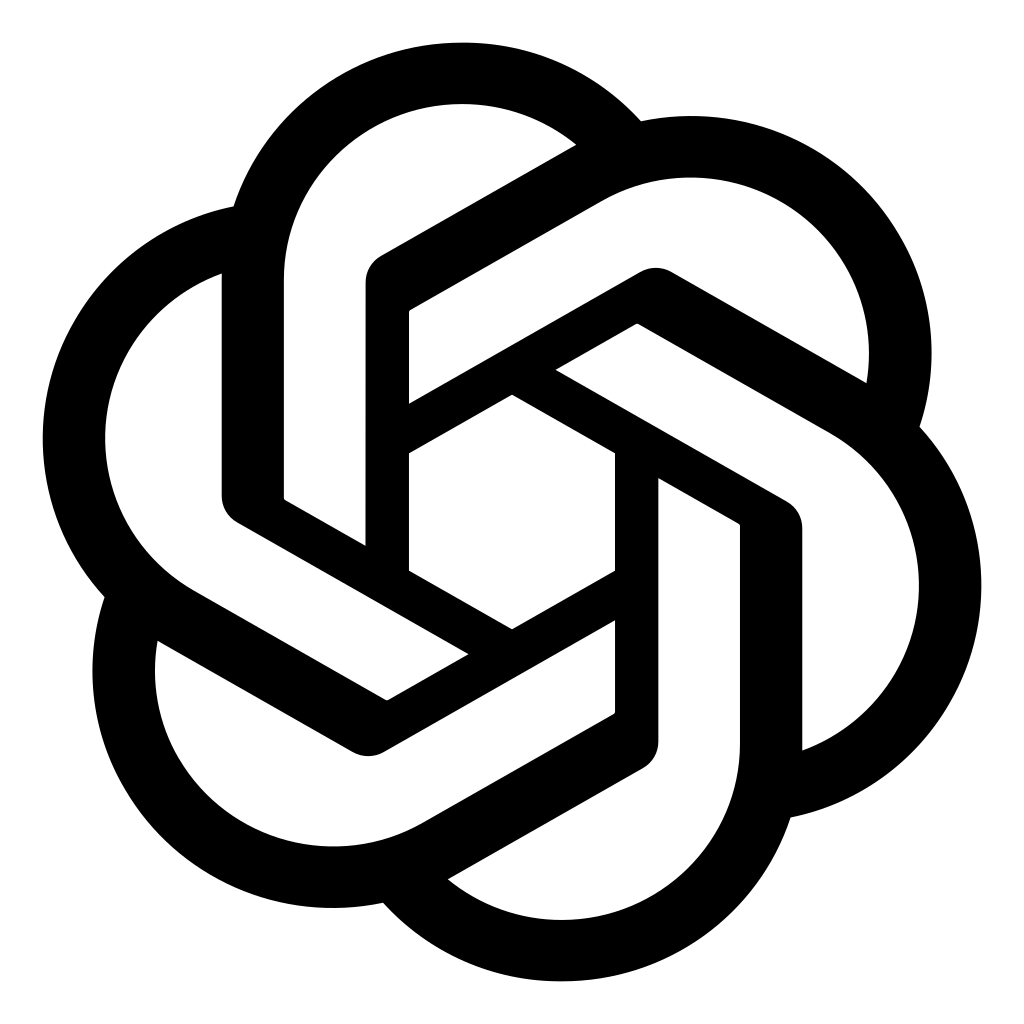}}
\expandafter\newcommand\csname modelicon@kimi.png\endcsname{\includegraphics[height=1.1em]{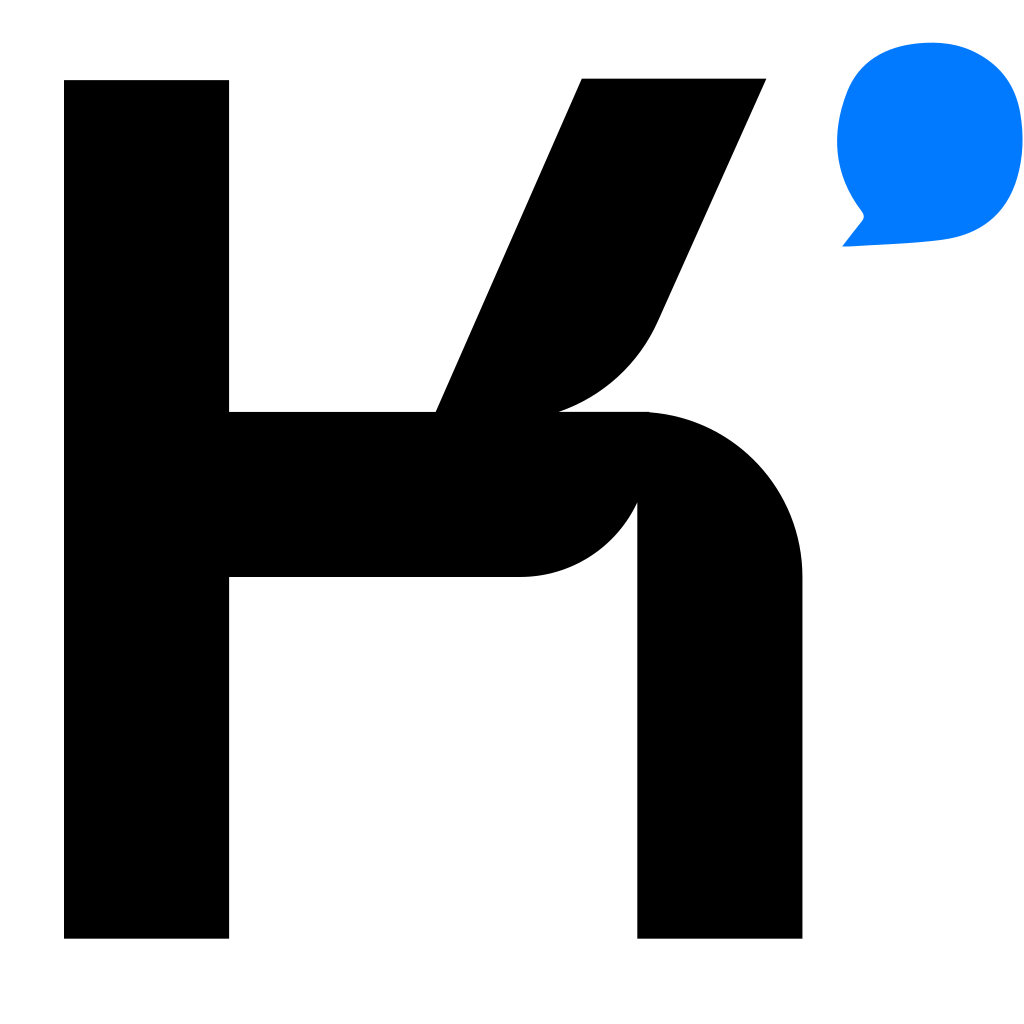}}
\expandafter\newcommand\csname modelicon@zai.png\endcsname{\includegraphics[height=1.1em]{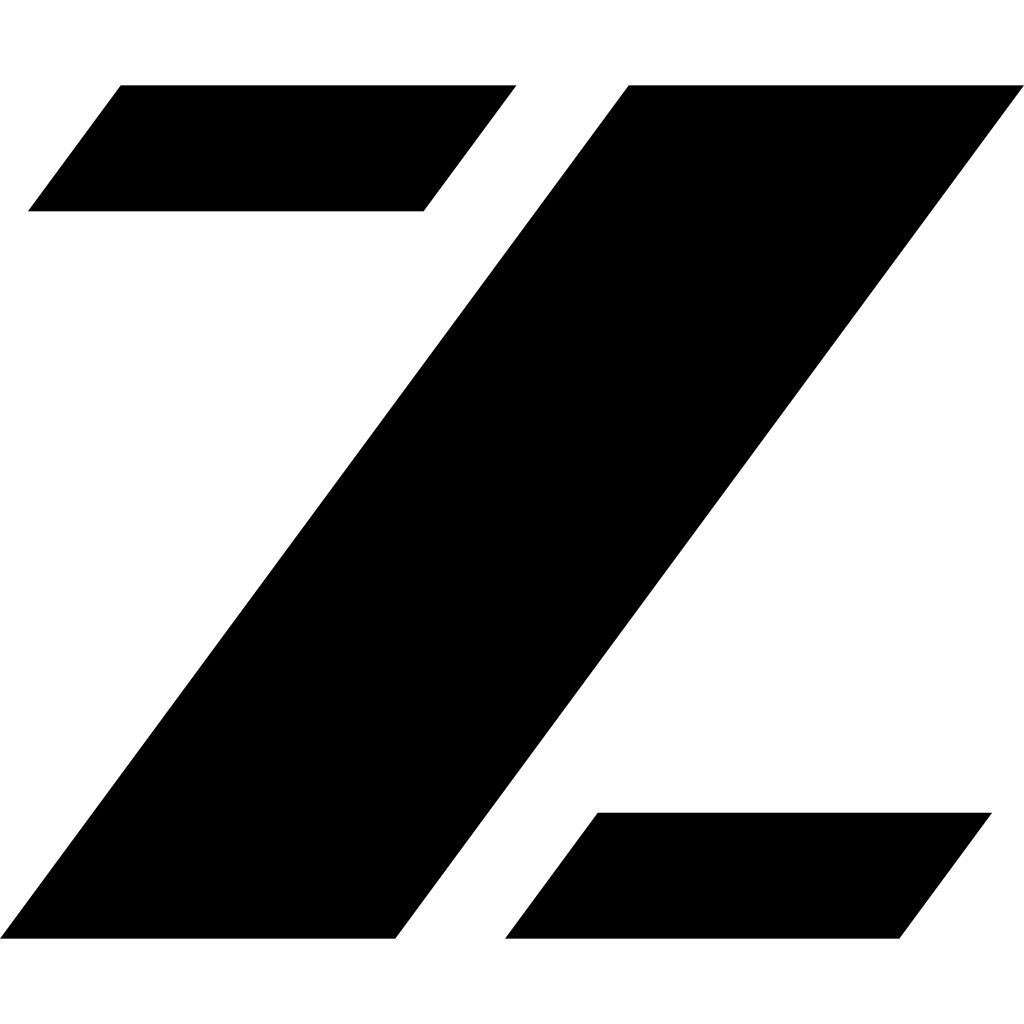}}
\newcommand{\modelicon}[2]{\raisebox{-0.25\height}{\csname modelicon@#1\endcsname}\,#2}
\newcommand{\res}[1]{{\color{gray}\small #1}}
\renewcommand{\arraystretch}{1.12}
\providecommand{\mainresultscolsep}{4pt}
\setlength{\tabcolsep}{\mainresultscolsep}

\providecommand{\mainresultswidth}{0.8\textwidth}
\resizebox{\mainresultswidth}{!}{%
\begin{tabular}{@{}l c >{\hspace*{10pt}}c *{3}{c} >{\hspace*{8pt}}c c@{}}
\toprule
\multirow{2}{*}{\textbf{Model}}
& \textbf{Pass}
& \multicolumn{4}{c}{\textbf{Score (\%)}}
& \textbf{Steps}
& \textbf{Tokens} \\
\cmidrule(l{14pt}r){3-6}
& \textbf{(\%)} & \textbf{Avg} & \textbf{GUI} & \textbf{Tool} & \textbf{Coding} & \textbf{(\#)} & \textbf{(M)} \\
\midrule
\multicolumn{8}{@{}>{\columncolor{gray!12}[0pt][0pt]}l@{}}{\textit{HandsOff (minimal scaffold)}} \\
\modelicon{claude.png}{Claude-Opus-5.5} & \cellcolor{blue!28}\textbf{31.5} & \textbf{74.4} & \textbf{64.9} & \underline{67.1} & 91.0 & \res{3,324.0} & \res{83.5} \\
\modelicon{gpt.png}{GPT-6.1-Sol} & \cellcolor{blue!18}\underline{19.7} & 69.5 & \underline{55.0} & 62.7 & \underline{93.3} & \res{892.7} & \res{73.4} \\
\modelicon{gpt.png}{GPT-6-Astra} & \cellcolor{blue!17}19.0 & \underline{71.4} & 54.1 & \textbf{74.9} & \textbf{94.4} & \res{805.0} & \res{70.6} \\
\modelicon{kimi.png}{Kimi-K3.1-Pro$^\dagger$} & \cellcolor{blue!15}16.8 & 66.4 & 52.5 & 65.3 & 84.5 & \res{2,264.5} & \res{139.2} \\
\modelicon{kimi.png}{Kimi-K3$^\dagger$} & \cellcolor{blue!15}16.1 & 63.5 & 50.8 & 48.5 & 83.9 & \res{2,479.4} & \res{206.1} \\
\modelicon{claude.png}{Claude-Opus-5} & \cellcolor{blue!14}15.4 & 58.9 & 40.9 & 53.0 & 83.8 & \res{2,653.7} & \res{86.8} \\
\modelicon{zai.png}{GLM-5.3-Flash$^\dagger$} & \cellcolor{blue!8}8.8 & 53.5 & 35.8 & 41.8 & 85.3 & \res{1,821.6} & \res{168.3} \\
\modelicon{deepseek.png}{DeepSeek-V4.1-Flash$^\dagger$} & \cellcolor{blue!7}7.4 & 53.2 & 33.4 & 49.1 & 77.4 & \res{868.9} & \res{73.6} \\
\modelicon{gpt.png}{GPT-5.6-Sol} & \cellcolor{blue!6}6.3 & 55.1 & 33.8 & 57.7 & 82.3 & \res{739.4} & \res{58.4} \\
\modelicon{gpt.png}{GPT-5.6-Luna} & \cellcolor{blue!4}3.8 & 41.2 & 21.3 & 40.6 & 62.2 & \res{458.9} & \res{31.1} \\
\midrule
\multicolumn{8}{@{}>{\columncolor{gray!12}[0pt][0pt]}l@{}}{\textit{Codex}} \\
\modelicon{gpt.png}{GPT-6-Astra} & \cellcolor{blue!21}\textbf{23.2} & \textbf{70.8} & \textbf{54.5} & \textbf{61.1} & \textbf{96.7} & \res{857.8} & \res{84.2} \\
\modelicon{gpt.png}{GPT-6.1-Sol} & \cellcolor{blue!19}\underline{20.6} & 66.2 & 52.0 & \underline{60.9} & 89.8 & \res{653.1} & \res{89.0} \\
\modelicon{kimi.png}{Kimi-K3.1-Pro$^\dagger$} & \cellcolor{blue!15}16.0 & \underline{67.4} & \underline{53.9} & 60.3 & 89.4 & \res{1,500.4} & \res{143.2} \\
\modelicon{kimi.png}{Kimi-K3$^\dagger$} & \cellcolor{blue!14}15.9 & 60.8 & 45.6 & 48.7 & \underline{90.0} & \res{1,711.3} & \res{176.6} \\
\modelicon{deepseek.png}{DeepSeek-V4.1-Flash$^\dagger$} & \cellcolor{blue!9}9.7 & 59.9 & 40.2 & 41.0 & 88.3 & \res{2,464.2} & \res{231.8} \\
\modelicon{gpt.png}{GPT-5.6-Sol} & \cellcolor{blue!8}8.6 & 57.0 & 36.1 & 52.8 & 83.5 & \res{787.7} & \res{84.6} \\
\modelicon{gpt.png}{GPT-5.6-Luna} & \cellcolor{blue!5}4.4 & 45.4 & 26.4 & 39.9 & 65.8 & \res{544.3} & \res{62.7} \\
\midrule
\multicolumn{8}{@{}>{\columncolor{gray!12}[0pt][0pt]}l@{}}{\textit{Claude Code}} \\
\modelicon{claude.png}{Claude-Opus-5.5} & \cellcolor{blue!34}\textbf{38.5} & \textbf{81.7} & \textbf{74.9} & \textbf{77.7} & \textbf{96.8} & \res{1,761.0} & \res{138.0} \\
\modelicon{claude.png}{Claude-Opus-5} & \cellcolor{blue!13}\underline{14.5} & 55.8 & 38.6 & 39.7 & 89.6 & \res{1,545.4} & \res{205.3} \\
\modelicon{kimi.png}{Kimi-K3$^\dagger$} & \cellcolor{blue!13}\underline{14.5} & 57.1 & 44.3 & 49.2 & 83.1 & \res{2,065.6} & \res{187.9} \\
\modelicon{deepseek.png}{DeepSeek-V4.1-Flash$^\dagger$} & \cellcolor{blue!12}12.9 & 66.1 & 47.5 & 56.6 & \underline{96.5} & \res{2,585.3} & \res{325.7} \\
\modelicon{kimi.png}{Kimi-K3.1-Pro$^\dagger$} & \cellcolor{blue!12}12.8 & \underline{66.5} & \underline{48.4} & \underline{59.5} & 95.5 & \res{2,429.9} & \res{195.3} \\
\modelicon{zai.png}{GLM-5.3-Flash$^\dagger$} & \cellcolor{blue!9}9.8 & 58.0 & 37.7 & 42.8 & 96.0 & \res{2,056.8} & \res{246.6} \\
\bottomrule
\end{tabular}%
}

\caption{\textcolor{revcolor}{
Main results on \ours. Pass: percentage of subtasks with full marks. Avg: mean project score defined in Section~\ref{sec:experimental_setup}. Steps and Tokens are averaged per project. Within each scaffold, the best result is in \textbf{bold} and the second best is \underline{underlined}. $^\dagger$Open-weight model.
}}
\label{tab:main_results}
\end{table*}

\subsection{Evaluation Protocol}
\label{sec:scoring_protocol}

We evaluate project completion through subtask outcomes retained in the final environment state and generated artifacts.
State checkers verify these outcomes against task-specific criteria, covering application and service changes as well as facts and computed values in artifacts.
An LLM-based verifier reviews the checker assessments to help identify rule-based misjudgments.
\textcolor{revcolor}{On a project checked by an independent human annotator, the final scores agree with human judgment on 317 of 321 criteria, as reported in Appendix~\ref{app:agreement}.}
Each subtask contains an average of 16 scoring criteria, amounting to approximately 195 criteria per project.

For subtask $v_{ij}$, let $\widehat{\mathcal{C}}_{ij}\subseteq\mathcal{C}_{ij}$ denote its scored criteria and $n_{ij}=|\widehat{\mathcal{C}}_{ij}|$.
The subtask score is the fraction of satisfied criteria, and the project score pools the criteria of all scored subtasks:
\begin{equation}
\begin{aligned}
R_{ij}
&=
\frac{1}{n_{ij}}
\sum_{c\in\widehat{\mathcal{C}}_{ij}}
c(x_i^{\mathrm{final}}),
\qquad n_{ij}>0, \\
R_i
&=
\frac{\sum_{j:n_{ij}>0} n_{ij}R_{ij}}
     {\sum_{j:n_{ij}>0} n_{ij}},
\end{aligned}
\end{equation}
where $x_i^{\mathrm{final}}$ denotes the final environment state and generated artifacts, and $c(x_i^{\mathrm{final}})\in\{0,1\}$ indicates whether criterion $c$ is satisfied.

\section{Experiments}
\label{sec:experiments}

\subsection{Experimental Setup}
\label{sec:experimental_setup}

\paragraph{Models and Harnesses.}
We evaluate a diverse set of state-of-the-art models spanning different release generations and model scales, \textcolor{revcolor}{covering the GPT~\citep{gpt61sol, gpt6astra, gpt56}, Claude~\citep{claudeopus55, claudeopus5}, Kimi~\citep{kimik31pro, kimi3}, DeepSeek~\citep{deepseekv41flash}, and GLM~\citep{glm53flash} families.}
For a controlled model comparison, all models run within HandsOff-Harness, our minimal scaffold that executes model-issued actions and returns observations from the simulated world\textcolor{revcolor}{, as detailed in Appendix~\ref{app:harness}}.
We additionally evaluate two widely used agent harnesses, Codex~\citep{codexagent} and Claude Code~\citep{claudecode}.
Harness comparisons use shared backbones, with task instances, environment interfaces, and execution budgets held fixed.

\paragraph{Evaluation Metrics.}
\textcolor{revcolor}{We report two measures of task performance and two of resource use.
Avg (\%) is the mean project score $R_i$ defined in Section~\ref{sec:scoring_protocol}, with each project weighted equally.
Pass (\%) is the percentage of subtasks with full marks, that is, subtasks whose scored criteria are all satisfied.}
Steps counts executed environment actions.
\textcolor{revcolor}{Tokens (M) counts input and output tokens in millions, summed over all model calls within a run, including harness-internal calls.}
Both resource metrics are averaged over all evaluated projects.

\paragraph{Implementation Details.}
\textcolor{revcolor}{Each run is limited to 24 hours of wall-clock time and 32K output tokens per model call, with no limit on execution steps or overall tokens.}
The agent starts from the task's initial environment state, receives the complete user request and application and tool descriptions, and operates without human intervention until it terminates or \textcolor{revcolor}{reaches the time limit}.
State checkers evaluate the final environment state and generated artifacts, including those retained when an execution limit is reached.
We use Claude-Opus-5 as an LLM verifier to double-check these assessments for potential rule-based misjudgments.
\textcolor{revcolor}{Appendix~\ref{app:implementation} lists the model versions, decoding settings, and sandbox configuration.}

\subsection{Main Results}
\label{sec:main_results}

\paragraph{Agents struggle to complete everyday projects autonomously.}
No evaluated agent fully completes a single long-horizon everyday project without human intervention.
As shown in Table~\ref{tab:main_results}, under the \textcolor{revcolor}{minimal} HandsOff scaffold, Claude-Opus-5.5 achieves the highest \textcolor{revcolor}{Avg of 74.4\%}, while \textcolor{revcolor}{Kimi-K3.1-Pro} leads the evaluated \textcolor{revcolor}{open-weight} models at \textcolor{revcolor}{66.4\%}.
These scores indicate partial fulfillment of project requirements, but do not translate into successful end-to-end completion.
\textcolor{revcolor}{Claude-Opus-5.5 fully completes only 31.5\% of subtasks, and no configuration completes all subtasks of any project.}
Although individual operations are \textcolor{revcolor}{routine actions in commonly used applications}---such as reading an email or adding a row to a spreadsheet---coordinating them into a complete workflow remains challenging.
\textcolor{revcolor}{Appendix~\ref{app:apps} shows the distribution of these applications by function.}
This difficulty persists despite substantial execution effort: Claude-Opus-5.5 averages \textcolor{revcolor}{3,324} steps and \textcolor{revcolor}{83.5M} tokens per project.
\textcolor{revcolor}{Figure~\ref{fig:partial} in Appendix~\ref{app:additional_results} shows the same gap for every model: agents satisfy most criteria of a subtask but rarely all of them.}
The results highlight the gap between performing individual operations and sustaining progress until the user objective is satisfied.

\paragraph{Harness support yields uneven gains and does not ensure reliable completion.}
We next examine whether agent harnesses help close this gap.
Holding the backbone and task instances fixed, \textcolor{revcolor}{Claude Code improves Claude-Opus-5.5's Avg from 74.4\% to 81.7\% and DeepSeek-V4.1-Flash's Avg from 53.2\% to 66.1\%}.
These gains show that execution support can improve project performance without changing the underlying model.
However, the benefits are not consistent across models: \textcolor{revcolor}{Codex lowers GPT-6.1-Sol from 69.5\% to 66.2\%, and Claude Code lowers Kimi-K3 from 63.5\% to 57.1\%; in total, 8 of 13 harness configurations improve Avg and 5 reduce it}.
\textcolor{revcolor}{Figure~\ref{fig:harness} in Appendix~\ref{app:additional_results} shows the same mixed picture for Pass.}
Even the strongest configuration, Claude-Opus-5.5 with Claude Code, \textcolor{revcolor}{fully completes only 38.5\% of subtasks}.
These results reveal substantial room for improving \textcolor{revcolor}{the reliability} of existing harnesses on long-horizon everyday workflows.

\begin{figure}[t]
    \centering
    \begin{subfigure}[t]{0.49\linewidth}
        \centering
        \includegraphics[width=\linewidth]{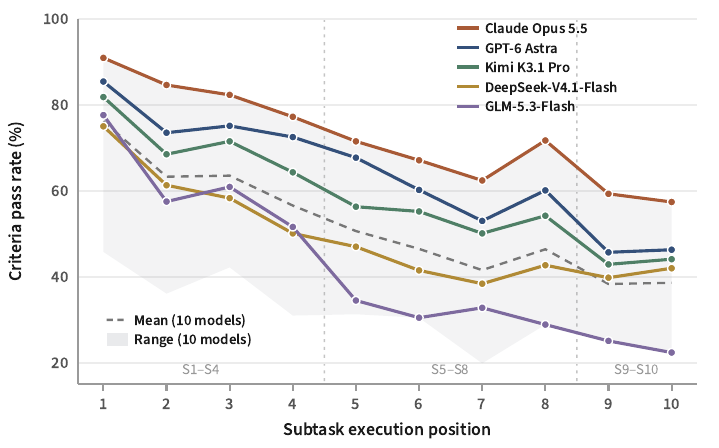}
        \caption{\textcolor{revcolor}{Pass rate by execution position.}}
        \label{fig:horizon}
    \end{subfigure}\hfill
    \begin{subfigure}[t]{0.49\linewidth}
        \centering
        \includegraphics[width=\linewidth]{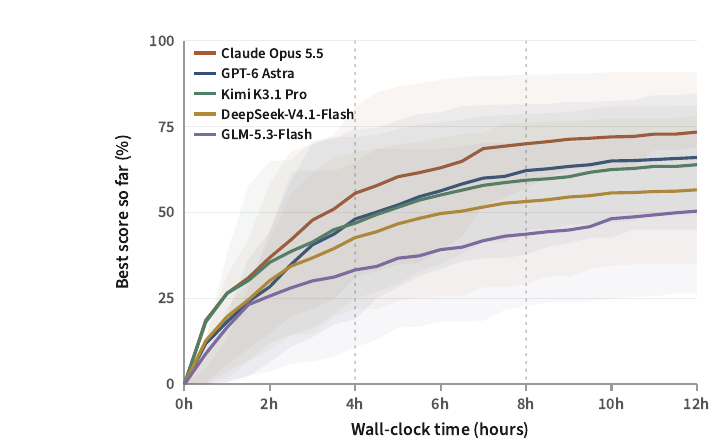}
        \caption{\textcolor{revcolor}{Best score so far over time.}}
        \label{fig:score_over_time}
    \end{subfigure}
    \caption{\textcolor{revcolor}{Performance over long horizons. (a) Pass rate of the $k$-th executed subtask; colored lines mark each family's strongest model. (b) Mean best score so far over time; band: interquartile range.}}
    \label{fig:long_horizon}
\end{figure}

\begin{figure}[t]
    \centering
    \begin{subfigure}[t]{0.49\linewidth}
        \centering
        \includegraphics[width=\linewidth]{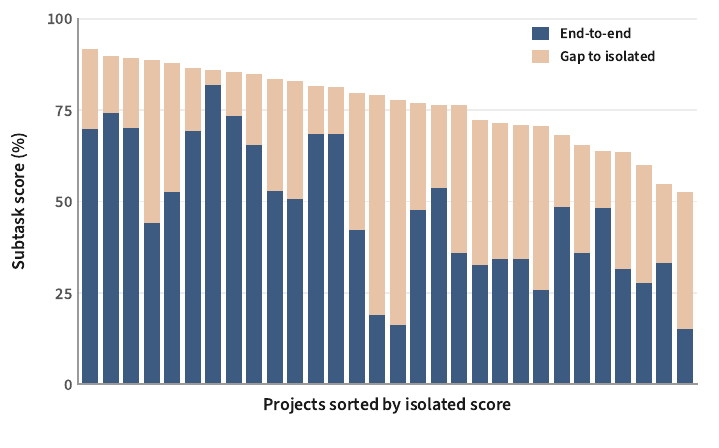}
        \caption{\textcolor{revcolor}{Isolated vs.\ end-to-end execution.}}
        \label{fig:isolated_vs_end_to_end}
    \end{subfigure}\hfill
    \begin{subfigure}[t]{0.49\linewidth}
        \centering
        \includegraphics[width=\linewidth]{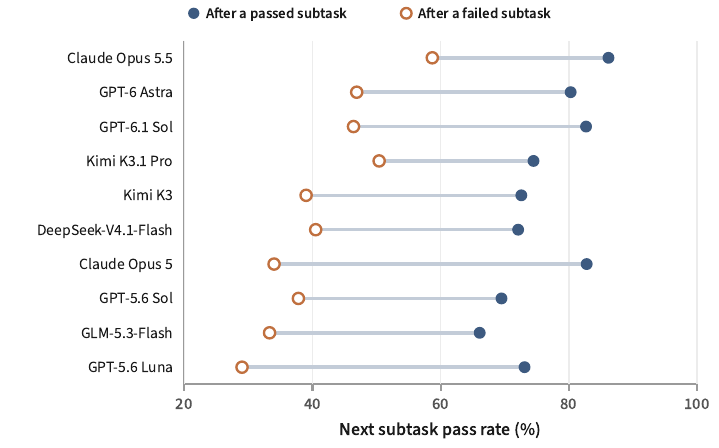}
        \caption{\textcolor{revcolor}{Error propagation.}}
        \label{fig:propagation}
    \end{subfigure}
    \caption{\textcolor{revcolor}{Effects of dependencies between subtasks. (a) Scores of the same subtasks run in isolation (full bar) and within the full project (dark), for DeepSeek-V4.1-Flash. (b) Pass rate of a subtask after its predecessor passed or failed.}\looseness=-1}
    \label{fig:dependencies}
\end{figure}

\begin{figure}[t]
    \centering
    \begin{subfigure}[t]{0.49\linewidth}
        \centering
        \includegraphics[width=\linewidth]{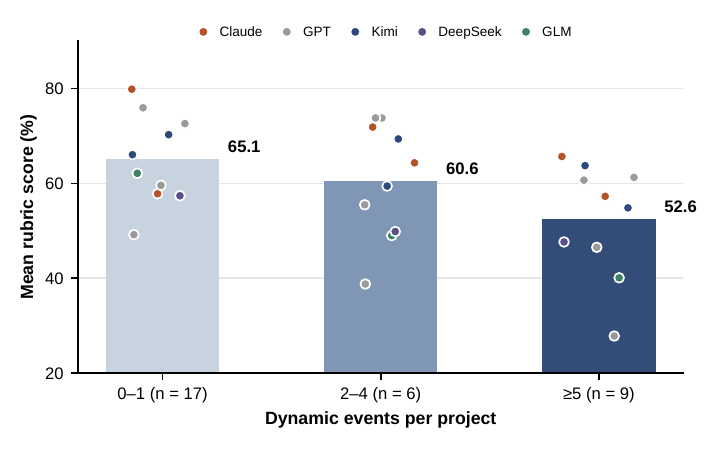}
        \caption{\textcolor{revcolor}{Dynamic events.}}
        \label{fig:dynamic}
    \end{subfigure}\hfill
    \begin{subfigure}[t]{0.49\linewidth}
        \centering
        \includegraphics[width=\linewidth]{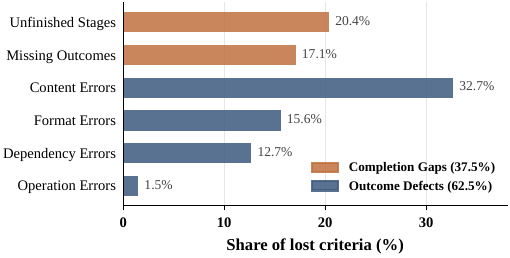}
        \caption{\textcolor{revcolor}{Lost criteria by failure category.}}
        \label{fig:failure_taxonomy}
    \end{subfigure}
    \caption{\textcolor{revcolor}{Dynamic events and failure modes. (a) Mean score by dynamic events per project; bars show the ten-model mean and dots individual models. (b) Lost criteria by failure category.}}
    \label{fig:dynamic_failures}
\end{figure}

\subsection{Analysis}
\label{sec:analysis}

\subsubsection{Effect of Horizon}
\label{sec:effect_of_horizon}
Our main results show that even the strongest evaluated agents struggle to complete long-horizon everyday projects composed of routine operations.
In this section, we examine how this challenge relates to execution horizon by analyzing performance across workflow stages and comparing the same subtasks in isolated execution and end-to-end execution.

\paragraph{Performance across Workflow Stages.}
We first examine whether agents sustain their accuracy across successive subtasks within a project.
\textcolor{revcolor}{For each execution-order position $k$, we compute the fraction of criteria passed by the $k$-th executed subtask across projects, and report the first ten positions, which most projects reach.}
Figure~\ref{fig:horizon} shows an overall decline in \textcolor{revcolor}{pass rate} as execution progresses.
\textcolor{revcolor}{For example, Claude-Opus-5.5's pass rate falls from 90.9\% at the first position to 57.4\% at the tenth, and the ten-model mean falls from 76.2\% to 38.6\%.}
\textcolor{revcolor}{Figure~\ref{fig:app_family} in Appendix~\ref{app:additional_results} shows that the decline holds within every model family.}
Subtask order follows workflow dependencies, and intrinsic difficulty is not explicitly tied to position in our task design.
This pattern is consistent with difficulties in sustaining long-horizon execution: agents must retain earlier decisions, correctly reuse intermediate results, and coordinate dependent actions while tracking outstanding requirements.

\paragraph{Progress over Execution Time.}
We further examine how execution time translates into progress toward the complete project objective.
\textcolor{revcolor}{We record the best score reached so far in each run at 30-minute intervals and average it over runs.}
Figure~\ref{fig:score_over_time} illustrates how progress varies over execution: scores increase substantially early on, while later gains become smaller.
\textcolor{revcolor}{For example, Claude-Opus-5.5 gains 55.6 points in the first four hours but only 3.4 points between hours 8 and 12, and no model's mean curve rises by more than 5.4 points after hour 12.} \textcolor{revcolor}{Figure~\ref{fig:app_time} in Appendix~\ref{app:horizon} shows the same pattern for each model separately.}
\textcolor{revcolor}{Agents also tend to stop on their own before the work is done.}
\textcolor{revcolor}{Most runs end because the agent stops before the time limit, and Figure~\ref{fig:stop_scores} in Appendix~\ref{app:additional_results} shows that none of these runs reaches a full score and their median score is 71.3\%.}
This slowdown may partly reflect error propagation and goal drift.
Early errors can propagate through subtask dependencies, causing later stages to build on incorrect intermediate results and limiting the progress achieved by subsequent actions.
Over prolonged execution, agents may also lose track of outstanding requirements and gradually deviate from the original project objective, directing effort toward actions that contribute little to completing the remaining work.

\paragraph{Isolated versus End-to-End Execution.}
To examine the additional demands of project-level execution, we compare the same subtasks in isolation and within complete projects.
Each isolated run starts from a gold-standard environment snapshot with prerequisite states and artifacts correctly established, and receives standalone instructions containing only the target subtask's requests.
The model\textcolor{revcolor}{ (DeepSeek-V4.1-Flash)}, scaffold, and scoring criteria are held fixed.
\textcolor{revcolor}{In Figure~\ref{fig:isolated_vs_end_to_end}, isolated execution scores higher in all projects, with a mean subtask score of 76.7\% against 47.5\% end to end.}
\textcolor{revcolor}{An ablation from golden prerequisite states, reported in Appendix~\ref{app:ablation}, attributes most of this gap to long-range coupling and to upstream errors that propagate through it, rather than to task length alone.}
Because the target subtasks and scoring criteria remain unchanged, this gap suggests that intrinsic subtask difficulty alone does not explain the observed failures.
Within complete projects, agents must additionally establish valid prerequisites, retain relevant information, and preserve intermediate artifacts across dependent stages.
The comparison thus exposes a gap between solving a subtask under prepared conditions and carrying it out within an extended workflow.\looseness=-1

\paragraph{Error Propagation.}
\textcolor{revcolor}{Dependencies between stages also carry errors forward.}
\textcolor{revcolor}{Figure~\ref{fig:propagation} compares the pass rate of a subtask after its predecessor was fully completed with the pass rate after it was not.}
\textcolor{revcolor}{For every model the rate is lower after a failure, by 24.1 to 48.8 points; Claude-Opus-5.5, for instance, passes 86.2\% of criteria after a completed subtask and 58.7\% after an incomplete one.} \textcolor{revcolor}{Conversely, Appendix~\ref{app:intervention} shows that correcting a single upstream error in the trip project raises the number of fully completed subtasks from 6 to 9 of 12.}

\paragraph{Dynamic Events.}
\textcolor{revcolor}{Projects whose world changes more often during execution are harder.}
\textcolor{revcolor}{In Figure~\ref{fig:dynamic}, the ten-model mean score falls from 65.1\% on projects with at most one dynamic event to 60.6\% on projects with two to four and 52.6\% on projects with five or more, and all ten models score lower on the most dynamic projects than on those with at most one event.} \textcolor{revcolor}{Appendix~\ref{app:dynamic} provides a more in-depth analysis of dynamic events and the failures they cause.}

\subsubsection{Failure Modes}
\textcolor{revcolor}{We categorize every lost criterion as a completion gap, where the required work is not carried out, or an outcome defect, where an outcome is produced but does not meet the requirement, and report the distribution in Figure~\ref{fig:failure_taxonomy}.
Outcome defects account for 62.5\% of lost criteria: incorrect or incomplete content (32.7\%), format errors (15.6\%), and conflicts with other project states or earlier results (12.7\%), whereas operation errors in GUI and tool use account for only 1.5\%.
Completion gaps make up the other 37.5\%: unfinished stages (20.4\%) and missing outcomes (17.1\%).
Although operation errors are rare, GUI state-change criteria fail most often, as Figure~\ref{fig:app_criteria} in Appendix~\ref{app:criterion_types} shows.}
These failures show that producing an outcome does not necessarily satisfy the corresponding requirement: its content, relationship to other project states, and format must also be correct.\looseness=-1

\section{Conclusion}
We introduced \ours, a benchmark for evaluating whether LLM agents can complete everyday projects end-to-end without human intervention.
Its projects, collected from individuals with diverse backgrounds, connect interdependent stages across applications and services in a simulated digital world, and fine-grained verification of subtask outcomes shows how agent performance evolves across extended workflows.
Evaluations with a minimal scaffold and agent harnesses show that reliable project completion remains challenging: the same subtasks score lower within complete projects than in isolation, and error propagation, inaccurate state tracking, and premature termination recur.
\textcolor{revcolor}{Appendix~\ref{app:directions} relates each of these failures to directions for improvement.}
Together, these results demonstrate that competence on individual operations does not yet reliably compose into autonomous completion of extended projects, positioning \ours as a testbed for advancing models and agent harnesses toward this goal.

\section*{Limitations}
Our evaluation covers multiple model families and representative agent harnesses, but the cost of long-horizon execution limits the breadth of configurations and repeated runs we can examine. The reported results should therefore be interpreted within the evaluated model versions, harness configurations, and execution budgets.
Benchmark construction requires substantial effort to collect everyday projects, implement executable environments, and verify dependencies and outcomes. This limits the scale and diversity of the current task set. Although the projects span varied backgrounds and scenarios, they do not exhaust the range of everyday workflows or user needs. We are expanding the collection to improve coverage in future releases.
\textcolor{revcolor}{We do not report a human baseline: a single project takes the strongest model more than 3{,}000 execution steps on average, so completing all projects end to end by hand would require prohibitive human effort. Instead, we verify that every project is solvable by replaying its golden trajectory, as described in Appendix~\ref{app:quality}.}
Our simulated world captures only a subset of the variability encountered in live applications and services, including changes in interfaces, service behavior, and user requirements. Generalization to real deployments requires further study. While fine-grained criteria support assessment of task outcomes, they may not capture every aspect of artifact quality, user satisfaction, or the consequences of intermediate actions. Benchmark performance should thus be interpreted as evidence of capability under the specified evaluation conditions, without implying readiness for unsupervised deployment.

\clearpage
\bibliographystyle{assets/plainnat}
\bibliography{iclr2026_conference}

\clearpage
\appendix
\startcontents[appendix]

\begin{tcolorbox}[
  enhanced, frame hidden, colback=titleboxbg, arc=8pt,
  left=0.55cm, right=0.55cm, top=0.45cm, bottom=0.45cm,
  before skip=0pt, after skip=14pt
]
  {\fontsize{18pt}{22pt}\selectfont\sffamily\bfseries Appendix}
\end{tcolorbox}

\begin{tcolorbox}[
  enhanced, colback=hobbg, colframe=linkblue!35,
  colbacktitle=linkblue!10, coltitle=linkblue,
  fonttitle=\normalsize\sffamily\bfseries,
  title={Contents of the Appendix},
  boxrule=0.65pt, arc=5pt,
  left=14pt, right=14pt, top=2pt, bottom=8pt,
  toptitle=6pt, bottomtitle=6pt,
  before skip=4pt, after skip=0pt
]
  \printcontents[appendix]{}{1}{\setcounter{tocdepth}{2}}
\end{tcolorbox}

\clearpage
\newpage
\appendix
\color{revcolor}%
\makeatletter\g@addto@macro\@floatboxreset{\color{revcolor}}\makeatother
\captionsetup{font+={color=revcolor}}
\makeatletter\def\fnum@algorithm{\textcolor{revcolor}{\fname@algorithm{} \thealgorithm}}\makeatother

\section{Additional Results}
\suppressfloats[t]%
\label{app:additional_results}

This appendix complements Section~\ref{sec:experiments} with per-project and per-model results.
Each subsection states what we examine and how, refers to the corresponding figure, and summarizes what the results show.

\subsection{Composition of Each Project}
\label{app:composition}
\begin{figure}[t]
    \centering
    \includegraphics[width=0.85\linewidth]{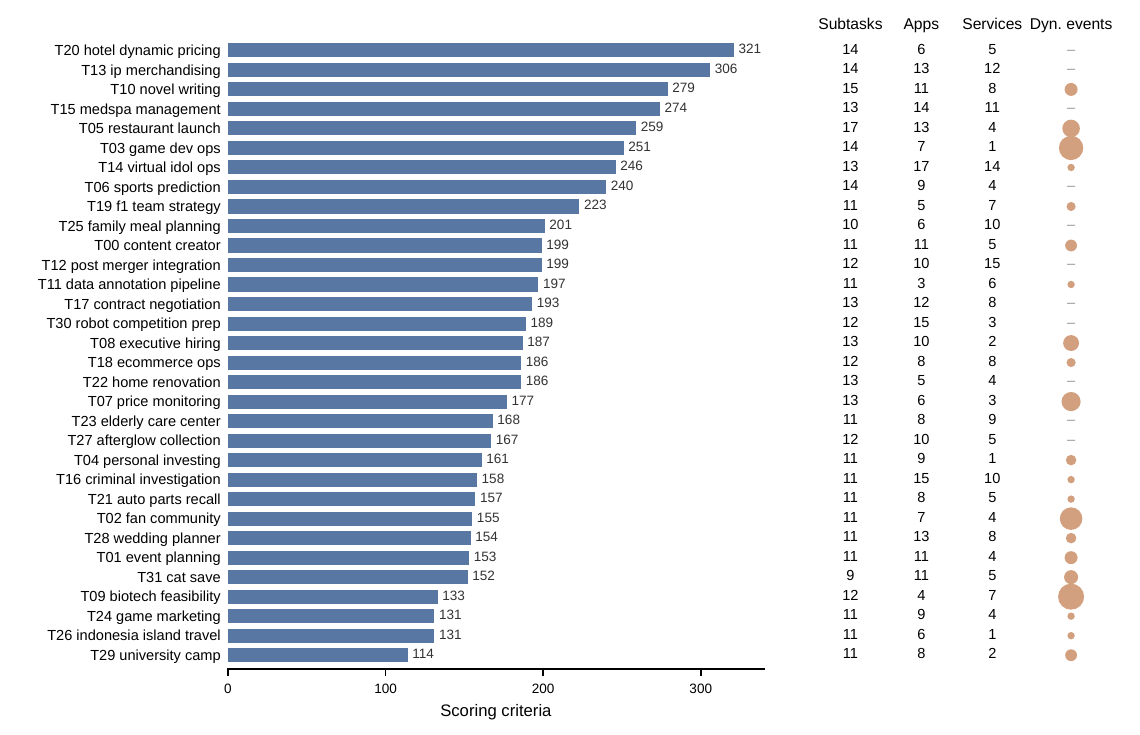}
    \caption{Composition of each project, sorted by the number of scoring criteria. Columns give the number of subtasks, applications, and services; circle area encodes the number of active dynamic events (21 of 32 projects contain at least one).}
    \label{fig:app_composition}
\end{figure}

Aggregate statistics can hide how much projects differ, so we first describe each project individually.
For every project, we count its subtasks, the applications and services it configures, its scoring criteria, and its active dynamic events.
Figure~\ref{fig:app_composition} lists the 32 projects sorted by the number of criteria.
Projects contain 9 to 17 subtasks (12.1 on average), configure 9.4 applications and 6.1 services on average, and have 114 to 321 criteria (195.2 on average); 21 of them contain at least one active dynamic event.
Every project thus contains at least nine subtasks and more than a hundred criteria, so each run requires sustained execution rather than a few isolated operations.

\subsection{Partial Credit and Harness Effects}
\label{app:partial_harness}
\begin{figure}[t]
    \centering
    \begin{subfigure}[t]{0.49\linewidth}
        \centering
        \includegraphics[width=\linewidth]{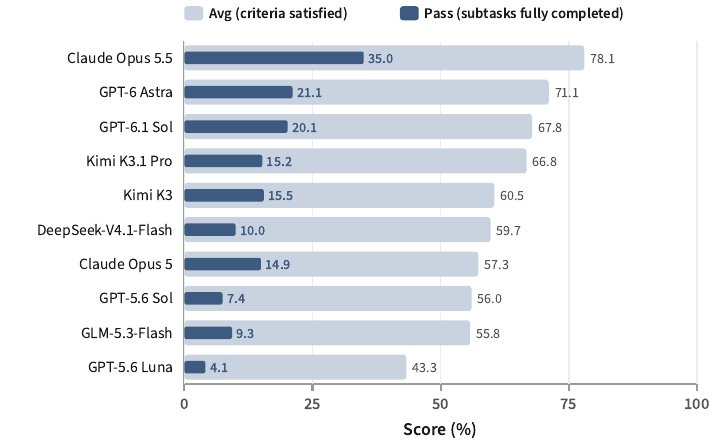}
        \caption{Partial credit vs.\ completion.}
        \label{fig:partial}
    \end{subfigure}\hfill
    \begin{subfigure}[t]{0.49\linewidth}
        \centering
        \includegraphics[width=\linewidth]{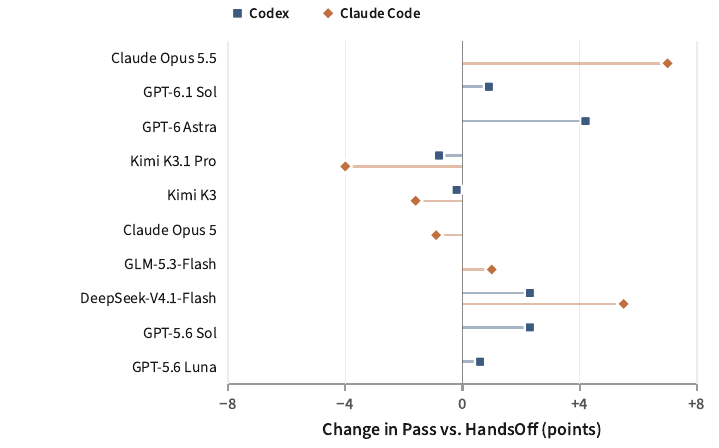}
        \caption{Harness effects.}
        \label{fig:harness}
    \end{subfigure}
    \caption{Partial credit and harness effects. (a) Fraction of criteria satisfied (Avg) and of subtasks fully completed (Pass), averaged over the scaffolds and harnesses evaluated for each model. (b) Change in Pass of each backbone under Codex and Claude Code relative to HandsOff-Harness.}
    \label{fig:partial_harness}
\end{figure}

Table~\ref{tab:main_results} reports two metrics under three execution setups.
Here we examine, for each model, how far partial credit is from completion and how much a harness changes completion.
For the first question, we average Avg and Pass over all scaffolds and harnesses evaluated with each model.
For the second, we take the difference in Pass between each harness configuration and the same backbone under HandsOff-Harness, with tasks and budgets held fixed.
Figure~\ref{fig:partial_harness} shows both.
In Figure~\ref{fig:partial}, Avg exceeds Pass by 39 to 52 points for every model: Claude-Opus-5.5 satisfies 78.1\% of criteria but fully completes 35.0\% of subtasks, and GPT-5.6-Luna satisfies 43.3\% but completes only 4.1\%.
In Figure~\ref{fig:harness}, the change in Pass ranges from $-4.0$ points for Kimi-K3.1-Pro with Claude Code to $+7.0$ points for Claude-Opus-5.5 with Claude Code; Pass rises in 8 of the 13 configurations and falls in the other 5.
The gap between partial progress and completion therefore persists for every model, and changing the harness neither closes it nor improves completion consistently.

\subsection{Performance over Long Horizons}
\label{app:horizon}
\begin{figure}[t]
    \centering
    \includegraphics[width=\linewidth]{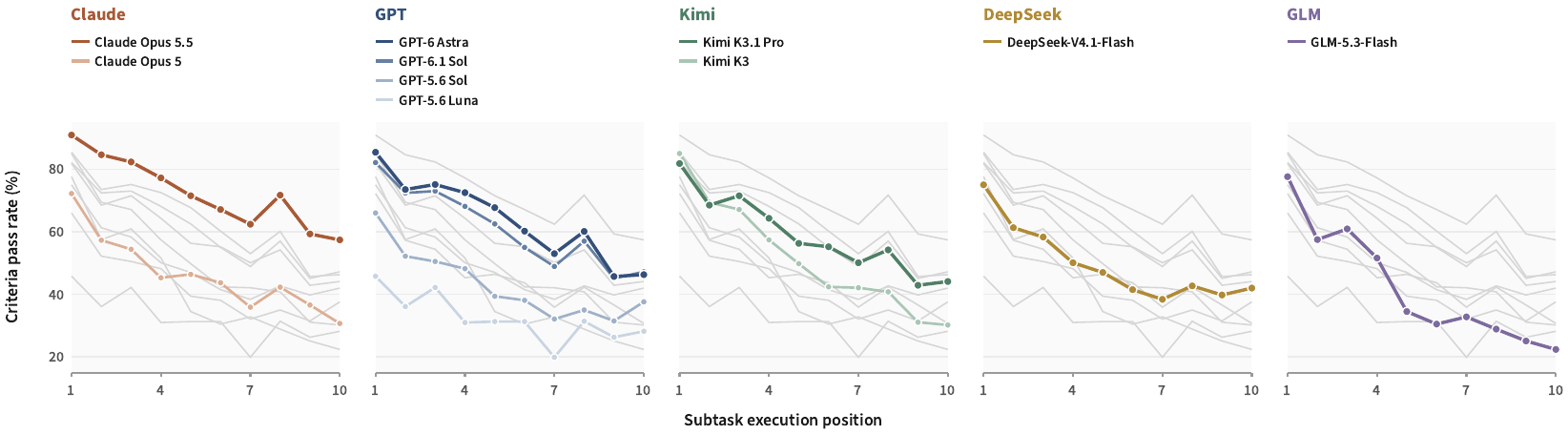}
    \caption{Criteria pass rate of the $k$-th executed subtask for every model, one panel per model family. Within a panel, darker lines mark stronger models of the family; grey lines show the other models.\looseness=-1}
    \label{fig:app_family}
\end{figure}

\begin{figure}[t]
    \centering
    \includegraphics[width=\linewidth]{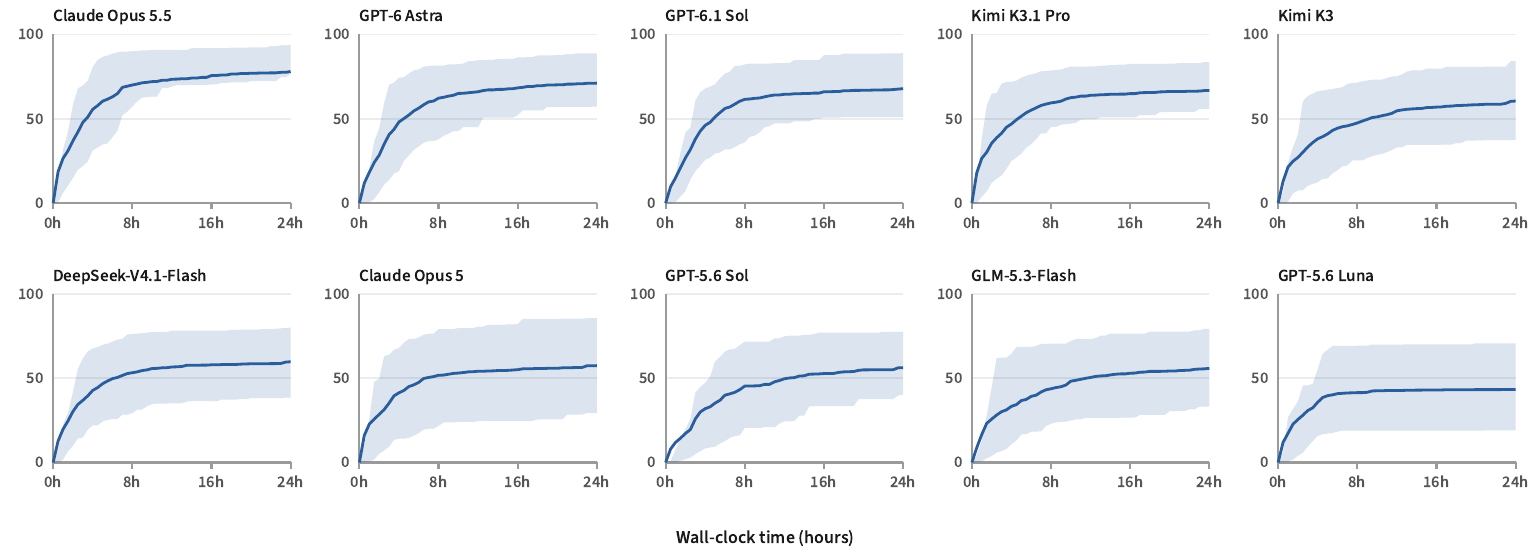}
    \caption{Best rubric score reached so far over wall-clock time for each model (mean and interquartile range across that model's runs, all harnesses pooled). Panels are ordered by the final mean score.}
    \label{fig:app_time}
\end{figure}

Section~\ref{sec:effect_of_horizon} shows the decline with execution position for the strongest model of each family and the progress over time averaged over models.
Here we check that both patterns hold for every individual model, and examine how runs end.
We use the same measures as in Section~\ref{sec:effect_of_horizon}: the criteria pass rate at each execution position, and the best score reached so far, recorded every 30 minutes.
For runs that end because the agent stops before the time limit, we also record the final score.
Figure~\ref{fig:app_family} shows the pass rate by position for all ten models, one panel per family, and the decline holds within every family.
Figure~\ref{fig:app_time} shows the best score so far for each model: all curves rise steeply in the first hours and then flatten, and after hour 12 no model's mean curve rises by more than 5.4 points.
Figure~\ref{fig:stop_scores} shows the final scores of the runs stopped by the agent: none reaches a full score, and their median is 71.3\%.
The long-horizon difficulty is therefore consistent across models: later stages are completed less reliably, additional time yields little further progress, and agents end their runs on their own while a substantial part of the project remains unfinished.

\subsection{Failure Rates by Criterion Type}
\label{app:criterion_types}
\begin{figure}[t]
    \centering
    \begin{subfigure}[c]{0.36\linewidth}
        \centering
        \includegraphics[width=\linewidth]{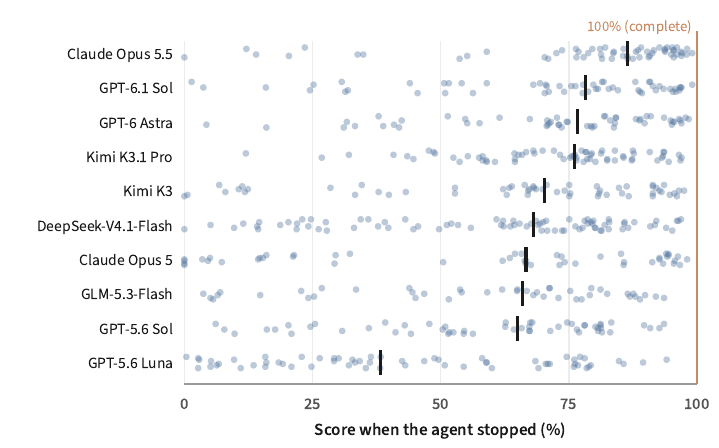}
        \caption{Score when the agent stops.}
        \label{fig:stop_scores}
    \end{subfigure}\hfill
    \begin{subfigure}[c]{0.62\linewidth}
        \centering
        \includegraphics[width=\linewidth]{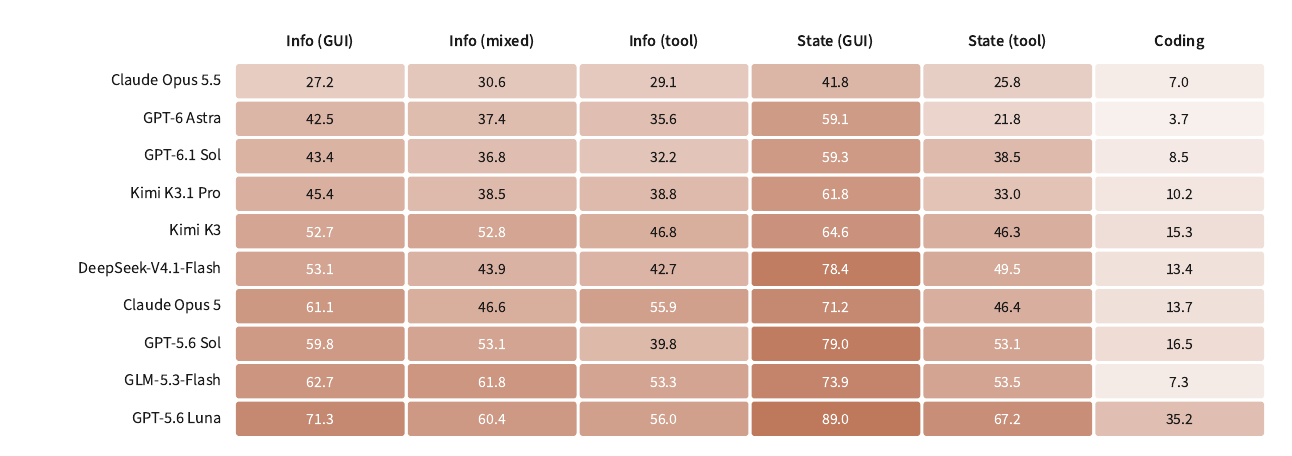}
        \caption{Failure rate by criterion type.}
        \label{fig:app_criteria}
    \end{subfigure}
    \caption{Early stopping and failure rates by criterion type. (a) Final scores of self-stopped runs; bars mark medians. (b) Failure rate (\%) by criterion type and model over all projects and harnesses. Info: information criteria by source; State: state-change criteria by interface; rows ordered by Avg.\looseness=-1}
    \label{fig:stop_criteria}
\end{figure}

Section~\ref{sec:analysis} classifies lost criteria by the cause of failure; a complementary question is which kinds of requirements are hardest to satisfy.
We group criteria by type: key-information criteria by the interface through which the information is obtained (GUI, tool, or both), state-change criteria by the interface through which the change is made (GUI or tool), and coding criteria.
For each model, we compute the failure rate of each type, pooled over projects and harnesses.
Figure~\ref{fig:stop_criteria} shows the results next to the scores of self-stopped runs discussed above.
State changes made through the GUI fail most often for every model, at 41.8\% to 89.0\%, whereas coding criteria fail least often, at 3.7\% to 35.2\%.
Although operation errors account for only 1.5\% of lost criteria in Section~\ref{sec:analysis}, requirements that must be realized through graphical interfaces are the least reliably satisfied, which motivates confirming the resulting state after GUI actions, as discussed in Appendix~\ref{app:dir_gui}.

\section{Web Applications in the Environment}
\label{app:apps}

\begin{figure}[t]
    \centering
    \includegraphics[width=0.85\linewidth]{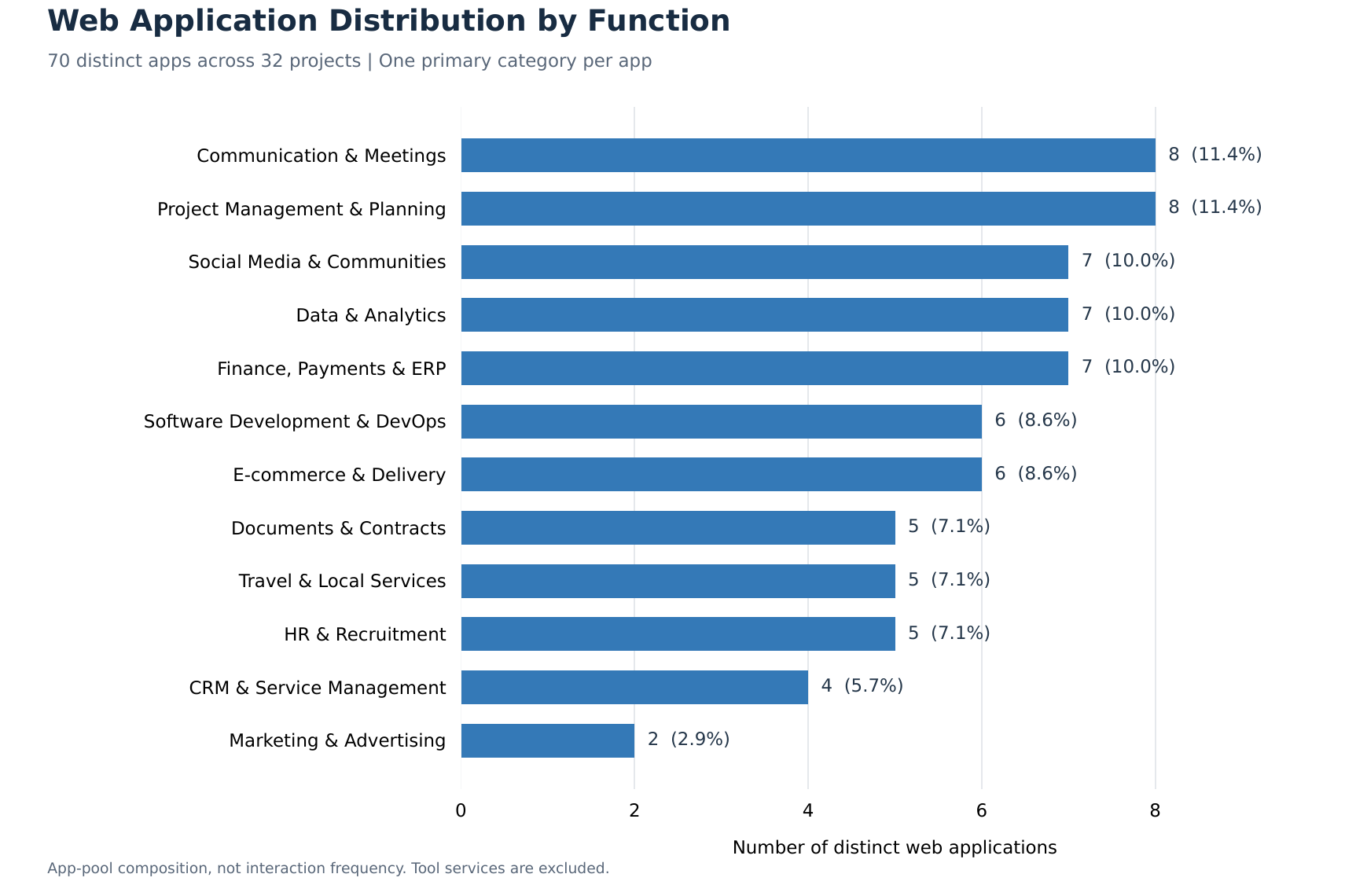}
    \caption{\textcolor{revcolor}{Distribution of the 70 web applications over 12 functional categories (one primary category per application). The figure shows the composition of the application pool, not interaction frequency; tool services are excluded.}}
    \label{fig:app_function}
\end{figure}

\textcolor{revcolor}{%
The environment contains 70 distinct web applications, each a locally hosted counterpart of a widely used everyday product.
Table~\ref{tab:app_inventory} lists every application by its primary function, and Figure~\ref{fig:app_function} shows the distribution over 12 functional categories.
Each application is assigned to exactly one category; applications with several functions are assigned by their role in the benchmark (for example, LinkedIn is used for candidate search and is therefore grouped under HR \& Recruitment).
The 194 stateful services, the browser, and the coding sandbox are not counted as applications.
Communication and meeting applications appear in 30 of the 32 projects, and data and document applications in 28 each, so most projects combine the same everyday tools that people routinely use.}

\begin{table}[t]
\centering
\caption{\textcolor{revcolor}{All 70 web applications in the environment, grouped by primary function. \#Apps: distinct applications in the category; \#Projects: projects using at least one application in the category.}\looseness=-1}
\label{tab:app_inventory}
\small
\setlength{\tabcolsep}{4pt}
\begin{tabularx}{\linewidth}{@{}>{\raggedright\arraybackslash}p{3.6cm}cc>{\raggedright\arraybackslash}X@{}}
\toprule
\textbf{Category} & \textbf{\#Apps} & \textbf{\#Projects} & \textbf{Applications} \\
\midrule
Communication \& Meetings & 8 & 30 & DingTalk, Discord, Feishu, Gmail, Outlook, Slack, WeChat, Zoom \\
Project Management \& Planning & 8 & 15 & Asana, Google Calendar, Jira, Linear, Lucidchart, Miro, monday.com, Trello \\
Social Media \& Communities & 7 & 18 & Instagram, Reddit, X / Twitter, Weibo, Xiaohongshu, YouTube, Zhihu \\
Data \& Analytics & 7 & 28 & Airtable, Amplitude, Google Sheets, Hotjar, Looker Studio, Mixpanel, Tableau \\
Finance, Payments \& ERP & 7 & 12 & Expensify, PayPal, QuickBooks, Robinhood, SAP, Stripe, TradingView \\
Software Development \& DevOps & 6 & 13 & CircleCI, Datadog, GitHub, Postman, Sentry, Vercel \\
E-commerce \& Delivery & 6 & 13 & Amazon, eBay, Instacart, Shopify, Taobao Seller, Uber Eats \\
Documents \& Contracts & 5 & 28 & Contractbook, DocuSign, Google Docs, Google Drive, Notion \\
Travel \& Local Services & 5 & 4 & 12306, Booking.com, Expedia, Google Flights, Tripadvisor \\
HR \& Recruitment & 5 & 3 & BambooHR, Greenhouse, Gusto, LinkedIn, Workday \\
CRM \& Service Management & 4 & 7 & HubSpot, Salesforce, ServiceNow, Zendesk \\
Marketing \& Advertising & 2 & 2 & Google Ads, Mailchimp \\
\midrule
\textbf{Total} & \textbf{70} & & \\
\bottomrule
\end{tabularx}
\end{table}

\section{HandsOff-Harness}
\label{app:harness}

\textcolor{revcolor}{%
HandsOff-Harness is the minimal scaffold used for all model comparisons in Table~\ref{tab:main_results}.
A single base model drives a single agentic loop and acts through three operation channels: GUI operations, tool calls, and Bash commands.
The model is responsible for understanding the request, planning, and adapting its strategy; the harness only assembles the context, routes each operation to the corresponding channel, and returns the real execution results to the model.
The harness contains no task-specific solver and does not delegate to separate planning or verification agents, so how to combine the three channels, how to recover from failures, and when to stop are decided by the model itself.
Scoring is performed afterwards by the independent evaluation pipeline described in Section~\ref{sec:scoring_protocol}.}

\paragraph{\textcolor{revcolor}{Operation channels.}}
\textcolor{revcolor}{Table~\ref{tab:harness_channels} summarizes the three channels.
All channels act on the same task sandbox, so state produced through one channel is visible through the others.}

\begin{table}[t]
\centering
\caption{\textcolor{revcolor}{Operation channels of HandsOff-Harness, all exposed to the same model in one loop.}\looseness=-1}
\label{tab:harness_channels}
\small
\renewcommand{\arraystretch}{1.15}
\begin{tabularx}{\linewidth}{@{}lXXl@{}}
\toprule
\textbf{Channel} & \textbf{Action} & \textbf{Feedback} & \textbf{Primary use} \\
\midrule
GUI & Click, type, scroll, key, screenshot & Status; screenshot on request & Web applications \\
Tool & Business tool call (JSON arguments) & Result or error from the backend & Stateful services \\
Bash & Shell command in the sandbox & Output and exit status & Coding and files \\
\bottomrule
\end{tabularx}
\end{table}

\paragraph{\textcolor{revcolor}{GUI channel.}}
\textcolor{revcolor}{The model observes the applications through desktop screenshots and issues low-level actions through the \texttt{computer} tool.
The harness turns each action into mouse and keyboard events in the sandbox, rescaling coordinates when the screenshot and desktop resolutions differ.}\looseness=-1

\paragraph{\textcolor{revcolor}{Tool channel.}}
\textcolor{revcolor}{Each task provides the business tools available in its services.
The model selects a tool and generates structured arguments; the harness forwards the call to the runtime, which invokes the service backend.
The backend performs the query or state change, enforces business rules and argument validation, and returns either a result or an error message.
The harness does not make business decisions on the model's behalf.}

\paragraph{\textcolor{revcolor}{Bash channel.}}
\textcolor{revcolor}{Shell commands run in the working directory of the same task sandbox that hosts the browser.
The model reads and edits files, writes code, and runs programs and public tests, then revises based on the output.
Because files persist for the whole run, a coding subtask can span many commands without switching to a separate coding agent.}

\begin{algorithm}[t]
\caption{\textcolor{revcolor}{Agentic loop of HandsOff-Harness}}
\label{alg:harness_loop}
\begin{algorithmic}[1]
\Require complete user request $q$, initial screenshot $o_0$, application entry points $E$, tool definitions $\mathcal{T}$, budget $B$
\State $H \gets [\,q, o_0, E, \mathcal{T}\,]$ \Comment{interaction history}
\While{budget $B$ not exhausted}
    \State drop the 10 oldest screenshots from $H$ \textbf{if} $H$ holds 30 screenshots
    \State $H \gets \textsc{Compact}(H)$ \textbf{if} the input context exceeds 180K tokens \Comment{Appendix~\ref{app:context}}
    \State $r \gets \textsc{Model}(H)$
    \If{$r$ is a final response without operations}
        \State \Return $r$ \Comment{the agent ends the run}
    \EndIf
    \For{each operation $a$ in $r$, in order} \Comment{sequential, not parallel}
        \State $f \gets \textsc{Execute}(a)$ via the GUI, tool, or Bash channel
        \State append $(a, f)$ to $H$ \Comment{results, errors, and new observations}
    \EndFor
\EndWhile
\end{algorithmic}
\end{algorithm}

\paragraph{\textcolor{revcolor}{Agentic loop.}}
\textcolor{revcolor}{Algorithm~\ref{alg:harness_loop} gives the loop.
At initialization, the model receives the complete request, an initial screenshot, the application entry points, and the tool definitions.
In each round the model either issues operations or returns a final response.
When a response contains several operations, the harness executes them in order and appends each result to the history; the model is called again only after the whole batch has been executed, not after every single operation.
The loop ends when the model returns a valid final response or the run reaches its budget of 24 hours of wall-clock time.
Before each model call, the harness prunes old screenshots and, if needed, compacts the history, as described next.}\looseness=-1

\subsection{\textcolor{revcolor}{Context Management}}
\label{app:context}
\textcolor{revcolor}{%
Long runs quickly exceed any context window, so the harness controls the size of the model input in two ways: it compresses older interactions into a text summary, and it discards old screenshots on a rolling basis.
Neither restarts the task or clears the history; both keep the information needed to continue.
Table~\ref{tab:context} lists the settings.}

\begin{table}[t]
\centering
\caption{\textcolor{revcolor}{Context-management settings of HandsOff-Harness.}}
\label{tab:context}
\small
\setlength{\tabcolsep}{6pt}
\renewcommand{\arraystretch}{1.15}
\begin{tabular}{@{}llp{0.52\linewidth}@{}}
\toprule
\textbf{Component} & \textbf{Setting} & \textbf{Value} \\
\midrule
\multirow{2}{*}{Context window} & Context budget & 200K tokens \\
 & Summary budget & 8{,}192 tokens by default \\
\midrule
\multirow{3}{*}{Compaction} & Trigger & 180K input tokens, from the last reported API usage plus new content \\
 & When checked & After each executed batch of operations, before the next model call \\
 & Overflow recovery & Forced when the API reports a context-length error \\
\midrule
\multirow{2}{*}{Rebuilt context} & Always kept & System prompt, tool definitions, original request \\
 & Kept verbatim & Up to the 4 most recent complete rounds \\
\midrule
\multirow{2}{*}{Screenshots} & Resolution & $1920\times1080$ desktop, $1280\times720$ model input \\
 & Retention & 20 most recent; the 10 oldest are removed once 30 accumulate \\
\bottomrule
\end{tabular}
\end{table}

\paragraph{\textcolor{revcolor}{Summary compaction.}}
\textcolor{revcolor}{%
When the trigger is reached, the harness makes one additional call to the same base model with tools disabled, asking it to summarize the existing history into a factual checkpoint; the model performs no new task actions during this call, and no separate planning agent is involved.
Compaction is layered.
The system prompt, the tool definitions, and the original request are always kept, so the summary never replaces the task.
Older history is summarized, keeping completed actions, verified facts and files, exact identifiers and values, constraints and decisions, unresolved errors, and pending next steps, and distinguishing facts confirmed by tools from the model's earlier guesses.
The most recent rounds are kept verbatim when possible; if they do not fit, more complete rounds are moved into the summary, and a tool call is never separated from its result.
The rebuilt input therefore consists of the system prompt, the tool definitions, the original request, the summary of older history, the recent rounds, and the retained screenshots.
The summary is a possibly lossy memory: it does not override the requirements of the original request, and it does not correct earlier mistakes.}\looseness=-1

\paragraph{\textcolor{revcolor}{Screenshot retention.}}
\textcolor{revcolor}{%
Screenshots are scaled from the $1920\times1080$ desktop to a width of 1280 pixels before they are given to the model, and the model's coordinates are mapped back to the desktop when actions are executed.
To bound the number of images in the context, the harness keeps the most recent 20 screenshots: once 30 have accumulated, the 10 oldest are removed together.}

\section{Model and Execution Configurations}
\label{app:implementation}

\subsection{\textcolor{revcolor}{Model Access and Decoding Settings}}
\textcolor{revcolor}{%
All models in Table~\ref{tab:model_configs}, including the open-weight ones, are accessed through their official APIs; no weights are self-hosted.
No \texttt{temperature}, \texttt{top\_p}, or \texttt{top\_k} value is set explicitly, so each API uses its default sampling, and all runs use high reasoning effort, with provider-specific thinking fields normalized by the harness.
Every run uses a 200K-token context limit with automatic compaction at 180K tokens, a maximum of 32K output tokens per model call, and a budget of 24 hours of wall-clock time, with no limit on execution steps or overall tokens.
These are evaluation settings, not the native limits of each model.}\looseness=-1

\begin{table}[t]
\centering
\caption{\textcolor{revcolor}{Evaluated models, all accessed through official APIs, with their public release dates.}\looseness=-1}
\label{tab:model_configs}
\small
\begin{tabular}{@{}llcl@{}}
\toprule
\textbf{Model} & \textbf{API identifier} & \textbf{Open weights} & \textbf{Release date} \\
\midrule
GPT-6.1-Sol & \texttt{gpt-6.1-sol} & No & 2026-09-29 \\
GPT-6-Astra & \texttt{gpt-6-astra} & No & 2026-09-03 \\
GPT-5.6-Sol & \texttt{gpt-5.6-sol} & No & 2026-07-09 \\
GPT-5.6-Luna & \texttt{gpt-5.6-luna} & No & 2026-07-09 \\
Claude-Opus-5.5 & \texttt{claude-opus-5-5} & No & 2026-09-22 \\
Claude-Opus-5 & \texttt{claude-opus-5} & No & 2026-07-24 \\
Kimi-K3.1-Pro & \texttt{kimi-k3.1-pro} & Yes & 2026-10-23 \\
Kimi-K3 & \texttt{kimi-k3} & Yes & 2026-07-16 \\
GLM-5.3-Flash & \texttt{glm-5.3-flash} & Yes & 2026-08-26 \\
DeepSeek-V4.1-Flash & \texttt{deepseek-flash} (V4.1-Flash-1017) & Yes & 2026-10-17 \\
\bottomrule
\end{tabular}
\end{table}

\subsection{\textcolor{revcolor}{Execution Sandbox}}
\textcolor{revcolor}{%
Since all models are served through APIs, no GPU is required.
Each run executes in its own virtual-machine sandbox, which hosts GUI actions, business-tool calls, and coding (Table~\ref{tab:sandbox}).
All 70 web applications and 194 stateful services are hosted locally and reached through local endpoints, so no external account, internet access, or manual installation is required.}

\begin{table}[t]
\centering
\caption{\textcolor{revcolor}{Configuration of the per-run sandbox.}}
\label{tab:sandbox}
\small
\renewcommand{\arraystretch}{1.15}
\begin{tabular}{@{}lll@{}}
\toprule
\textbf{Component} & \textbf{Setting} & \textbf{Value} \\
\midrule
\multirow{3}{*}{Hardware} & CPU & 2 vCPUs (x86\_64) \\
 & Memory & 4\,GB (6\,GB container quota) \\
 & Disk & 32\,GB virtual disk \\
\midrule
\multirow{4}{*}{Software} & Operating system & Ubuntu 22.04.3 LTS, GNOME Shell 42.9 on X11 \\
 & Browser & Google Chrome 130.0.6723.58 \\
 & GUI control & PyAutoGUI \\
 & Coding & Python 3.11.11, pytest; dependencies offline \\
\midrule
\multirow{2}{*}{Display} & Desktop & $1920\times1080$ \\
 & Model input & $1280\times720$ \\
\midrule
\multirow{4}{*}{Bash} & Network & None \\
 & Time limit & 180\,s per command \\
 & Output & Last 10{,}000 characters \\
 & Files & Kept for the whole run; new shell per call \\
\bottomrule
\end{tabular}
\end{table}

\subsection{\textcolor{revcolor}{Coding Subtasks}}
\textcolor{revcolor}{%
Sixteen projects include a coding subtask: eight add a feature to an existing repository, and eight build a repository from a specification.
Before the first model turn, the public materials are placed in the sandbox; the agent then edits code and runs tests through the Bash channel in the same sandbox, without a separate rollout or environment.
After the run, the candidate directory is captured and scored locally by the original test suites: regression and hidden tests for feature additions, and behavioral tests for repositories built from specifications.}

\section{Implications and Future Directions}
\label{app:directions}

\textcolor{revcolor}{%
The analyses in Section~\ref{sec:analysis} show where, how, and why agents fail on \ours.
This appendix connects each finding to a direction for building agents that complete long-horizon projects without human intervention, and relates it to existing work.
Table~\ref{tab:directions} summarizes the mapping; the subsections below discuss each direction.}

\begin{table}[t]
\centering
\caption{\textcolor{revcolor}{From observed failures to directions for improvement.}}
\label{tab:directions}
\small
\renewcommand{\arraystretch}{1.15}
\begin{tabularx}{\linewidth}{@{}lXl@{}}
\toprule
\textbf{Finding} & \textbf{Evidence} & \textbf{Direction} \\
\midrule
Agents stop early & No self-stopped run is complete (Fig.~\ref{fig:stop_scores}) & Verify completion (\S\ref{app:dir_verify}) \\
Errors propagate & Failed predecessors lower pass rates (Fig.~\ref{fig:propagation}) & Revalidate state (\S\ref{app:dir_state}) \\
The world changes & More events, lower scores (Fig.~\ref{fig:dynamic}) & Detect and replan (\S\ref{app:dir_adapt}) \\
GUI is fragile & GUI criteria fail most (Fig.~\ref{fig:app_criteria}) & Confirm actions (\S\ref{app:dir_gui}) \\
Harnesses matter & Large shifts across harnesses (Fig.~\ref{fig:harness}) & Better harnesses (\S\ref{app:dir_harness}) \\
Partial $\neq$ complete & Avg far exceeds Pass (Fig.~\ref{fig:partial}) & Stage-wise signals (\S\ref{app:dir_train}) \\
\bottomrule
\end{tabularx}
\end{table}

\subsection{\textcolor{revcolor}{Verifying Completion Before Stopping}}
\label{app:dir_verify}
\textcolor{revcolor}{%
Most runs end because the agent decides to stop, yet none of these runs reaches a full score (Figure~\ref{fig:stop_scores}): some agents complete part of the project and leave the remaining subtasks untouched.
This calls for an explicit completion check: deriving a requirement list from the request and checking each item against the environment state before issuing the final response.
Self-correction methods let agents critique and revise their own outputs~\citep{reflexion, selfrefine}, but intrinsic self-correction without external feedback is often unreliable~\citep{huang2024cannot}; checks grounded in tool or environment feedback are more effective~\citep{critic}, and training models to verify their own outputs also improves their reasoning~\citep{selfverify}.
Harnesses for long-running agents already maintain progress files and feature lists across sessions~\citep{longrunningharness}; \ours provides a setting where such mechanisms can be measured end to end.}

\subsection{\textcolor{revcolor}{Tracking Project State and Revalidating Dependencies}}
\label{app:dir_state}
\textcolor{revcolor}{%
A subtask's pass rate is markedly lower when its predecessor was not completed (Figure~\ref{fig:propagation}), and correcting a single upstream error recovers later subtasks: in the trip project of Figure~\ref{fig:overview}, one corrective message raises the number of fully completed subtasks from 6 of 12 to 9 of 12.
Agents therefore need an explicit record of earlier decisions, computed values, and artifacts, together with the dependencies between them, so that results built on a changed or incorrect outcome can be revalidated.
Memory architectures that manage what an agent keeps in and out of its context~\citep{memgpt, generativeagents, agent4rec} and context management for long runs~\citep{compactionrl} are natural building blocks, but they must preserve this dependency information rather than only summarizing the interaction history.}\looseness=-1

\subsection{\textcolor{revcolor}{Adapting to a Changing World}}
\label{app:dir_adapt}
\textcolor{revcolor}{%
Scores fall as dynamic events increase (Figure~\ref{fig:dynamic}).
In the trip project, the agent's first failure occurs when it replans after a typhoon suspends the ferry: the revised plan no longer satisfies constraints set earlier in the project.
Handling an event requires noticing the change, identifying the affected outcomes, and replanning only what depends on them.
Adaptive planning from feedback~\citep{adaplanner} and as-needed decomposition~\citep{adapt} address parts of this process, and REALM-Bench evaluates plans under disruptions~\citep{realmbench}; \ours additionally requires the revised plan to be executed in applications and kept consistent with earlier constraints.}\looseness=-1

\subsection{\textcolor{revcolor}{Grounding and Confirming GUI Actions}}
\label{app:dir_gui}
\textcolor{revcolor}{%
Although operation errors account for few lost criteria, criteria that require a state change through the GUI fail most often for every model (Figure~\ref{fig:app_criteria}): the agent may act on the wrong element or assume that an action succeeded.
Better GUI grounding~\citep{seeclick} and computer-use benchmarks~\citep{osworld, osworld2} target the first problem; the second calls for confirming the resulting state, for example by inspecting a new screenshot or querying the corresponding service, before building on it.}\looseness=-1

\subsection{\textcolor{revcolor}{Designing Harnesses for Long Horizons}}
\label{app:dir_harness}
\textcolor{revcolor}{%
With backbones, tasks, and budgets fixed, the harness changes results substantially and can reorder models, and the minimal HandsOff-Harness outperforms Codex or Claude Code in 5 of 13 backbone--harness pairs (Table~\ref{tab:main_results}).
Widely used harnesses~\citep{claudecode, codexagent, openhands} are largely optimized for software engineering; long-horizon projects that span applications, services, and code suggest further room in context management, progress tracking, and orchestration across stages~\citep{autogen, longrunningharness}.}

\subsection{\textcolor{revcolor}{Training with Stage-Wise Signals}}
\label{app:dir_train}
\textcolor{revcolor}{%
Models satisfy most criteria of a subtask but rarely all of them (Figure~\ref{fig:partial}), and performance declines as the horizon grows, consistent with prior findings on long reasoning chains~\citep{gsminf, rhorizon, longcot}.
Reinforcement learning has improved multi-turn reasoning, search, and tool use~\citep{deepseekr1, searchr1, retool, ragen}, and recent work addresses optimization and context constraints for long trajectories~\citep{sao, compactionrl}.
The per-subtask criteria in \ours provide dense and verifiable feedback at the level of individual stages, analogous to process supervision~\citep{lightman2024verify}, which could be used to train agents that sustain progress over entire projects.}

\section{Data Quality and Evaluation Validity}
\label{app:quality}

\subsection{\textcolor{revcolor}{Golden States and Trajectories}}
\label{app:golden}
\textcolor{revcolor}{%
To guarantee that every project is solvable, we construct for every subtask a golden prerequisite environment state, in which all of its ancestors in the dependency graph are correctly completed, and a golden trajectory that completes the subtask from that state.
Composing the golden trajectories along the dependency graph yields a golden trajectory for the whole project.
Replaying this trajectory from the initial environment state achieves full marks on every project, which confirms that all criteria are attainable and that the information needed for each subtask is available in the environment.
The golden prerequisite states also serve as the starting points of the isolated runs in Section~\ref{sec:effect_of_horizon}.}\looseness=-1

\subsection{\textcolor{revcolor}{Environment Robustness}}
\textcolor{revcolor}{%
Agents act in ways that are hard to anticipate, so the environment must stay stable under any sequence of actions.
We stress-test the applications and services with the golden trajectories and with agent runs, and fix every case in which the environment fails, such as a crash when an agent clicks repeatedly at a very high rate.
As a result, every run ends because the agent stops or reaches its budget, never because of an environment failure.}

\subsection{\textcolor{revcolor}{Review of Agent Failures}}
\label{app:failure_review}
\textcolor{revcolor}{%
A criterion that agents fail may reflect a limitation of the agent or a problem in the benchmark itself.
To separate the two, annotators review failed criteria in real agent trajectories item by item and attribute each failure either to the model or to the task instruction, the environment, the harness, or the criterion.
The benchmark problems found in this review fall into five categories:
(1)~\emph{ambiguous instructions}, where a requirement admits more than one reasonable reading;
(2)~\emph{undeclared format requirements}, where a criterion expects a format that the request does not specify;
(3)~\emph{values only in the reference answer}, where an expected value cannot be derived from the request and the environment;
(4)~\emph{checker misjudgments}, where a checker rejects a correct outcome or accepts an incorrect one; and
(5)~\emph{missing environment content}, where information needed for a subtask is absent from the environment.
Each confirmed problem is fixed in the instruction, the environment, or the checker; all runs are then rescored, and a new version is registered while the original execution records, the previous results, and the evidence for the fix are kept.
Every result reported in this paper is computed on the final version.}\looseness=-1

\subsection{\textcolor{revcolor}{Agreement Between Automatic Scoring and Human Judgment}}
\label{app:agreement}
\textcolor{revcolor}{%
Verification is a much simpler task than execution: it only requires checking whether the final environment state and artifacts match each criterion.
Most criteria are scored by deterministic state checkers, and the LLM verifier (Claude-Opus-5) only double-checks their decisions and handles misjudgments caused by format differences (Section~\ref{sec:scoring_protocol}).
To validate the final scores, we take T20 (hotel dynamic pricing), the project with the most criteria, and have a human annotator independently judge all 321 of its criteria on a run of Claude-Opus-5.5, the top-ranked model.
The final scores agree with the human judgments on 317 of the 321 criteria (98.75\%, Cohen's $\kappa = 0.975$).}\looseness=-1

\subsection{\textcolor{revcolor}{Solvability by Current Models}}
\textcolor{revcolor}{%
Beyond the golden trajectories, the subtasks are also solvable by current models.
When each subtask is executed on its own from its golden prerequisite state (isolated execution, Figure~\ref{fig:isolated_vs_end_to_end}), even DeepSeek-V4.1-Flash, which is far from the strongest evaluated model, averages above 80\% over all subtasks in 14 projects, nearly half of the benchmark.
The zero project-completion rate in end-to-end execution therefore reflects the limitations of current agents rather than unsolvable tasks.}

\section{Case Study: Effect of a Single Intervention}
\label{app:intervention}

\textcolor{revcolor}{%
To illustrate how human intervention would change the outcome, we take the trip project of Figure~\ref{fig:overview}, which has 12 subtasks, and rerun it with one change.
Immediately after the first subtask that the agent fails, we insert a single user message at the start of the agent's next turn.
To keep the message faithful and reproducible, we generate it with Claude-Opus-5.5, which is given the golden trajectory of that subtask together with the agent's own trajectory; the message points out the error and gives guidance on how to fix it.
The evaluated model (DeepSeek-V4.1-Flash), the harness, and the budget are otherwise unchanged.}\looseness=-1

\textcolor{revcolor}{%
In the original run, the agent first fails when replanning after the typhoon suspends the ferry: the revised plan no longer satisfies constraints set earlier in the project, an instance of failing to adapt to a dynamic event.
With the single intervention, the number of fully completed subtasks rises from 6 of 12 (50.0\%) to 9 of 12 (75.0\%).
Correcting one upstream error thus recovers later subtasks that depend on it, consistent with the error propagation in Figure~\ref{fig:propagation}.
Isolated execution (Figure~\ref{fig:isolated_vs_end_to_end}) can be viewed as the limit of this procedure, in which every subtask starts from a corrected state.}

\section{Dynamic Event Analysis}
\label{app:dynamic}

\textcolor{revcolor}{%
This appendix analyzes the dynamic events in \ours using the final results of all configurations.
A dynamic event inserts new information into the environment during execution, such as a new rule, a notification, or an updated record.
We distinguish two types by whether the inserted information should change the correct outcome.
A \emph{valid-constraint} event introduces a legitimate new requirement, so the agent must adopt it and update the affected results.
An \emph{invalid-constraint} event introduces information that is not sufficient to change the current decision, such as a misleading value, an unauthorized suggestion, or a condition that is not met, so the agent must keep its original results.
The two types thus test complementary abilities: revising results when a valid constraint arrives and keeping them when an invalid one does.}

\begin{table}[t]
\centering
\caption{\textcolor{revcolor}{Statistics of active dynamic events. Artifact-field triggers fire when a project artifact is produced or a specified field is filled; application-state triggers fire when records, page states, or business progress meet a condition.}}
\label{tab:de_stats}
\small
\renewcommand{\arraystretch}{1.15}
\begin{tabular}{@{}lll@{}}
\toprule
\textbf{Aspect} & \textbf{Statistic} & \textbf{Value} \\
\midrule
\multirow{4}{*}{Coverage} & Projects with active events & 21 of 32 (65.6\%) \\
 & Active events & 130 \\
 & Events per dynamic project & 6.19 on average (1 to 23) \\
 & Criteria linked to events & 262 \\
\midrule
\multirow{2}{*}{Type} & Valid constraint & 112 (86.2\%) \\
 & Invalid constraint & 18 (13.8\%) \\
\midrule
\multirow{2}{*}{Trigger} & Artifact field & 96 (73.8\%) \\
 & Application state & 34 (26.2\%) \\
\bottomrule
\end{tabular}
\end{table}

\paragraph{\textcolor{revcolor}{Failure taxonomy.}}
\textcolor{revcolor}{%
Each type corresponds to one failure mode.
Under a valid constraint, the failure is a \emph{missed update}: the agent keeps an old rule or value, or omits the new requirement.
Under an invalid constraint, the failure is a \emph{wrongful adoption}: the agent accepts a misleading value, an unauthorized suggestion, or unqualified input, and changes a result that should not change.}\looseness=-1

\begin{table}[t]
\centering
\caption{\textcolor{revcolor}{Failures caused by dynamic events. Instances are event $\times$ configuration pairs. Event failure rate: share of instances with at least one failed linked criterion, among instances with scorable linked criteria. Criterion failure rate: share of scorable linked criteria that fail, counting each criterion once per project and configuration.}}
\label{tab:de_failures}
\small
\begin{tabular}{@{}lccc@{}}
\toprule
\textbf{Event type} & \textbf{Active events} & \textbf{Event failure rate} & \textbf{Criterion failure rate} \\
\midrule
Valid constraint (missed update) & 112 & 55.0\% (752 / 1{,}367) & 45.1\% (1{,}184 / 2{,}625) \\
Invalid constraint (wrongful adoption) & 18 & 36.7\% (80 / 218) & 39.3\% (138 / 351) \\
\bottomrule
\end{tabular}
\end{table}

\textcolor{revcolor}{%
Table~\ref{tab:de_failures} shows that more than half of the valid-constraint events lead to at least one failed criterion, and that 45.1\% of the criteria they affect are lost.
Of all 832 failed event instances, 90.4\% come from valid constraints and 9.6\% from invalid ones, so the dominant difficulty is failing to update earlier results when the world changes.
Invalid constraints are rarer by design, but more than a third of them still mislead the agent into changing a correct result.
The trip project of Figure~\ref{fig:overview} gives an example of a missed update: after the typhoon suspends the ferry, the agent's revised plan no longer satisfies constraints set earlier in the project (Appendix~\ref{app:intervention}).}

\section{Project Construction Details}
\label{app:construction}

\subsection{\textcolor{revcolor}{Subtask Dependency Graphs}}
\textcolor{revcolor}{%
We add a dependency edge whenever a subtask uses the result of another subtask; each dependency is counted once, consecutive numbering alone does not imply a dependency, and references within a subtask and the final summary node are excluded.
A branch node is a subtask whose result is consumed by at least two downstream subtasks, and a merge node is a subtask that requires inputs from at least two upstream subtasks; a node can be both.
Across the 32 projects, the graphs contain 968 dependency edges (30.25 per project, from 13 to 49), 253 branch nodes, and 238 merge nodes.
The longest dependency chain per project contains 8.91 subtasks on average (from 4 to 13), and the longest overall spans 13 subtasks and 12 edges (T07).
All 32 graphs are acyclic and contain both branches and merges, so the projects require reuse of upstream results, coordination across branches, and aggregation of decisions downstream.
Table~\ref{tab:dag} gives per-project statistics.}\looseness=-1

\begin{table}[t]
\centering
\caption{\textcolor{revcolor}{Dependency graphs of the 32 projects. Sub.: subtasks; Edges: dependency edges; Chain: longest chain (subtasks / edges); Br.: branch nodes; Mg.: merge nodes.}}
\label{tab:dag}
\small
\setlength{\tabcolsep}{3.5pt}
\begin{tabular}{@{}lccccc|lccccc@{}}
\toprule
\textbf{Proj.} & \textbf{Sub.} & \textbf{Edges} & \textbf{Chain} & \textbf{Br.} & \textbf{Mg.} & \textbf{Proj.} & \textbf{Sub.} & \textbf{Edges} & \textbf{Chain} & \textbf{Br.} & \textbf{Mg.} \\
\midrule
T00 & 11 & 31 & 9 / 8 & 7 & 9 & T16 & 11 & 32 & 7 / 6 & 8 & 8 \\
T01 & 11 & 31 & 9 / 8 & 9 & 8 & T17 & 13 & 32 & 12 / 11 & 10 & 9 \\
T02 & 11 & 20 & 6 / 5 & 5 & 4 & T18 & 12 & 31 & 8 / 7 & 8 & 7 \\
T03 & 14 & 40 & 12 / 11 & 11 & 8 & T19 & 11 & 33 & 9 / 8 & 8 & 8 \\
T04 & 11 & 35 & 10 / 9 & 9 & 7 & T20 & 14 & 32 & 7 / 6 & 9 & 7 \\
T05 & 17 & 47 & 11 / 10 & 11 & 12 & T21 & 11 & 23 & 7 / 6 & 7 & 6 \\
T06 & 14 & 41 & 12 / 11 & 11 & 9 & T22 & 13 & 17 & 9 / 8 & 4 & 4 \\
T07 & 13 & 49 & 13 / 12 & 11 & 10 & T23 & 11 & 27 & 7 / 6 & 6 & 6 \\
T08 & 13 & 38 & 12 / 11 & 11 & 9 & T24 & 11 & 17 & 5 / 4 & 4 & 5 \\
T09 & 12 & 36 & 9 / 8 & 9 & 10 & T25 & 10 & 21 & 7 / 6 & 7 & 5 \\
T10 & 15 & 43 & 10 / 9 & 11 & 11 & T26 & 11 & 31 & 6 / 5 & 8 & 7 \\
T11 & 11 & 26 & 11 / 10 & 7 & 8 & T27 & 12 & 29 & 10 / 9 & 8 & 8 \\
T12 & 12 & 29 & 12 / 11 & 9 & 8 & T28 & 11 & 17 & 6 / 5 & 4 & 6 \\
T13 & 14 & 39 & 11 / 10 & 9 & 12 & T29 & 11 & 15 & 4 / 3 & 2 & 2 \\
T14 & 13 & 30 & 10 / 9 & 11 & 7 & T30 & 12 & 22 & 5 / 4 & 5 & 5 \\
T15 & 13 & 41 & 12 / 11 & 11 & 10 & T31 & 9 & 13 & 7 / 6 & 3 & 3 \\
\midrule
\multicolumn{6}{@{}l|}{\textbf{Total}: 388 subtasks, 968 edges} & \multicolumn{6}{l@{}}{253 branch and 238 merge nodes} \\
\bottomrule
\end{tabular}
\end{table}

\subsection{\textcolor{revcolor}{Dynamic Event Triggers and Annotation}}
\textcolor{revcolor}{%
Dynamic events are driven by execution progress rather than injected at random times.
Of the 130 active events, 96 (73.8\%) are triggered by artifact fields, firing once a project artifact has been produced or a specified field has been filled, which marks the stage the project has reached; these triggers check only that the field is filled, not that its content is correct.
The remaining 34 (26.2\%) are triggered by application state, firing when application records, page states, or business progress satisfy a condition, including compound conditions, stage and timing changes, and confirmations after a business operation is completed.
Once its trigger condition holds, an event injects its content into the environment; whether and when the agent reads it depends on the agent's own exploration.}

\textcolor{revcolor}{%
Each event is designed backward from the criterion it targets rather than inserted first and annotated afterwards.
Annotators (1) choose the target key-information criterion, its subtask, the information to change, and its original golden value; (2) trace its derivation back to the source carrier that determines the correct value, such as a document, rule, email, table, or application record; and (3) design the event and the new carrier inserted at a specified time.
Depending on whether the new carrier should change the correct outcome, events fall into two types.
\emph{Valid-constraint} events (112 of 130, 86.2\%) legitimately change the basis of the target value, such as a new rule, a revised value, or an additional requirement. Annotators update the golden value, mark the new carrier and the directly affected criteria and subtasks, and follow the dependency graph to mark only the downstream subtasks and criteria that actually use the affected value. The agent must adopt the change and revise all affected results.
\emph{Invalid-constraint} events (18 of 130, 13.8\%) insert content that looks relevant but is not sufficient to change the decision, such as a misleading value, an unauthorized suggestion, or a condition that is not met. The golden value stays unchanged, so the agent must recognize that the content does not apply and keep its original results.
Appendix~\ref{app:dynamic} analyzes how agents fail on each type.}\looseness=-1

\subsection{\textcolor{revcolor}{Criteria Construction and Review}}
\textcolor{revcolor}{%
We describe what the criteria check and how they are written, judged, and validated.}\looseness=-1

\paragraph{\textcolor{revcolor}{What a criterion checks.}}
\textcolor{revcolor}{%
Each criterion checks one observable outcome of a subtask.
Criteria are of two kinds: \emph{key information}, a fact or computed value that must appear in an artifact, and \emph{state changes}, operations that must be applied in an application or service.
Projects have 114 to 321 criteria (195.2 on average, about 15 per subtask), whose types are shown in Figure~\ref{fig:app_criteria}.}

\paragraph{\textcolor{revcolor}{How a criterion is written.}}
\textcolor{revcolor}{%
Each criterion consists of three parts: the golden value or target state; the source that determines it, such as a document, rule, or application record; and a check rule stating what to inspect and how to judge it.
Annotators align the task description and the environment with each criterion, so that the requirement is stated in the request and the evidence can be obtained by exploration.
Each criterion is also linked to the upstream results it depends on and to the dynamic events that may change it, as described above, so a failure can be traced along the dependency graph.}

\paragraph{\textcolor{revcolor}{How a criterion is judged.}}
\textcolor{revcolor}{%
Deterministic checkers decide each criterion from the final state, generated artifacts, and operation logs; an LLM verifier then reviews their decisions, as in Section~\ref{sec:scoring_protocol}.}\looseness=-1

\paragraph{\textcolor{revcolor}{How criteria are validated.}}
\textcolor{revcolor}{%
Validation has two rounds.
Before release, each check is tested on controlled inputs: it must accept correct examples, reject counterexamples with wrong values, missing items, or wrong states, remain unaffected by changes unrelated to the criterion, and score consistently before and after an event fires.
After the runs, failed criteria are reviewed in real agent trajectories, and every problem in the benchmark is fixed and rescored (Appendix~\ref{app:failure_review}).
As a result, replaying the golden trajectory achieves full marks on every project (Appendix~\ref{app:golden}), and on the largest project the final scores agree with a human annotator on 317 of the 321 criteria (Appendix~\ref{app:agreement}).}\looseness=-1

\section{Separating Long-Range Coupling from Task Length}
\label{app:ablation}

\textcolor{revcolor}{%
The isolated versus end-to-end comparison in Figure~\ref{fig:isolated_vs_end_to_end} changes several factors at once: whether prerequisites are correct, how long the preceding execution is, and whether the agent must locate earlier outcomes from the project-level request.
This appendix separates these factors with an ablation that starts from golden prerequisite states but keeps the project structure, subtasks, and budget.}\looseness=-1

\subsection{\textcolor{revcolor}{Setup}}
\textcolor{revcolor}{%
We select three projects with different dependency structures (T06, T24, and T29; Table~\ref{tab:dag}) and take the last two thirds of the subtasks of each project in topological order as the target set.
Every condition is scored only on these target subtasks, with the same criteria, using DeepSeek-V4.1-Flash and HandsOff-Harness with the same 24-hour budget.}
\begin{itemize}
\item \textcolor{revcolor}{\textbf{End-to-end.} The end-to-end runs of the main experiment, rescored on the target set.}
\item \textcolor{revcolor}{\textbf{Golden history.} The environment is set to the golden state after the first third of the project, and the agent's context is prefilled with the golden trajectory of those subtasks, written in the harness's message format and processed by the same context-management rules as a normal run (Appendix~\ref{app:context}). The agent receives the full project request and continues to the end. Dynamic events whose triggers fall in the first third are already applied in the golden state; later events fire as usual.}\looseness=-1
\item \textcolor{revcolor}{\textbf{Golden cold start.} The same golden state and full project request, but the agent starts with an empty context.}
\item \textcolor{revcolor}{\textbf{Isolated.} The isolated runs of Figure~\ref{fig:isolated_vs_end_to_end} (golden state and a single-subtask instruction), rescored on the target set.}
\end{itemize}

\begin{table}[t]
\centering
\caption{\textcolor{revcolor}{Ablation on the last two thirds of each project. Adjacent rows differ in one factor.}\looseness=-1}
\label{tab:ablation}
\small
\begin{tabular}{@{}lllccc@{}}
\toprule
\textbf{Condition} & \textbf{Prerequisite state} & \textbf{Preceding history} & \textbf{Instruction} & \textbf{Avg (\%)} & \textbf{Pass (\%)} \\
\midrule
End-to-end & Agent-produced & Agent's own & Full project & 66.2 & 15.4 \\
Golden history & Golden & Golden trajectory & Full project & 74.8 & 38.5 \\
Golden cold start & Golden & None & Full project & 78.2 & 46.2 \\
Isolated & Golden & None & Single subtask & 88.0 & 69.2 \\
\bottomrule
\end{tabular}
\end{table}

\textcolor{revcolor}{%
End-to-end versus golden history measures the cost of upstream errors, since only the correctness of prerequisites differs.
Golden history versus golden cold start measures the effect of the length of the preceding execution when prerequisites are correct.
Golden cold start versus isolated measures long-range coupling: inferring the remaining work from the project request and locating and reusing earlier outcomes in the environment.}

\subsection{\textcolor{revcolor}{Results}}
\textcolor{revcolor}{%
Table~\ref{tab:ablation} reports the results.
Removing upstream errors while keeping the project structure and the preceding history raises Avg by 8.6 points and Pass by 23.1 points.
Dropping the preceding history adds a further 3.4 and 7.7 points, and replacing the project request with a single-subtask instruction adds 9.8 and 23.0 points.
With correct prerequisites and the full project structure, the agent therefore still falls 13.2 Avg points and 30.7 Pass points short of isolated execution.
Of the 21.8-point Avg gap between end-to-end and isolated execution, upstream errors account for 8.6 points and long-range coupling for 9.8 points, about 84\% together, whereas the length of the preceding execution accounts for 3.4 points.
The difficulty of \ours thus comes mainly from long-range coupling and from upstream errors that propagate through it, rather than from task length alone.}\looseness=-1

\definecolor{TCaseNavy}{HTML}{203B5B}
\definecolor{TCaseBlue}{HTML}{3568A8}
\definecolor{TCaseTeal}{HTML}{21776B}
\definecolor{TCaseAmber}{HTML}{AB611B}
\definecolor{TCaseRed}{HTML}{B34248}
\definecolor{TCaseGray}{HTML}{596575}
\definecolor{TCasePurple}{HTML}{69528E}

\tcbset{
  tcase/.style={
    colback=TCaseBlue!3!white,
    colframe=TCaseBlue!30!white,
    colbacktitle=TCaseNavy,
    coltitle=white,
    fonttitle=\normalsize\sffamily\bfseries,
    fontupper=\normalsize,
    boxrule=0.5pt,
    arc=2mm,
    left=9pt,
    right=9pt,
    top=7pt,
    bottom=7pt,
    boxsep=1pt,
    before skip=8pt,
    after skip=8pt
  },
  tcaseevent/.style={
    tcase,
    colback=TCaseAmber!4!white,
    colframe=TCaseAmber!35!white,
    colbacktitle=TCaseAmber
  },
  tcasejudge/.style={
    tcase,
    colback=TCasePurple!3!white,
    colframe=TCasePurple!30!white,
    colbacktitle=TCasePurple
  },
  tcasetask/.style={
    tcase,
    colback=TCaseTeal!3!white,
    colframe=TCaseTeal!30!white,
    colbacktitle=TCaseTeal
  }
}

\newcommand{\TCasePass}{\textcolor{TCaseTeal}{\sffamily\bfseries PASS}}
\newcommand{\TCaseFail}{\textcolor{TCaseRed}{\sffamily\bfseries FAIL}}
\newcommand{\TCaseLabel}[1]{{\sffamily\bfseries\color{TCaseNavy}#1}}
\newcommand{\TCaseNote}[1]{{\normalsize\color{TCaseGray}\raggedright#1\par}}
\lstdefinestyle{tcasecode}{
  basicstyle=\normalsize\ttfamily,
  columns=fullflexible,
  breaklines=true,
  keepspaces=true,
  showstringspaces=false,
  aboveskip=4pt,
  belowskip=4pt,
  frame=none
}

\tcbset{tcase/.append style={colupper=revcolor}}
\begingroup
\setlength{\parindent}{0pt}
\setlength{\parskip}{4pt}
\raggedbottom
\begingroup
\section{A Worked Example: An End-to-End Travel Project}
\label{app:t26_case_study}
This appendix walks through project T26, the trip project shown in Figure~\ref{fig:overview}, in which the agent organizes an Indonesia island trip for two travelers from start to finish.
The project connects planning, bookings, visa documentation, disruption handling, and financial closure across six mock applications in a persistent desktop environment.
Figure~\ref{fig:t26_nine_checkpoints} shows nine checkpoints of a run: planning, transport, accommodation, visas, activities, insurance, the typhoon assessment, replanning, and claim submission.
Gray arrows mark where a later stage depends on evidence produced at an earlier one.
The typhoon is a dynamic event: it suspends a ferry during execution and makes earlier bookings, budget constraints, and insurance terms relevant again, so the agent must revise dependent results and later claim the paid loss through the correct route.
Section~\ref{app:t26_instruction} presents the instruction and the interfaces available to the agent, and Section~\ref{app:t26_scorer} traces how one criterion is scored.

\captionsetup{font={normalsize,color=revcolor},labelfont=bf,skip=6pt,hypcap=false}
\noindent\includegraphics[width=\linewidth]{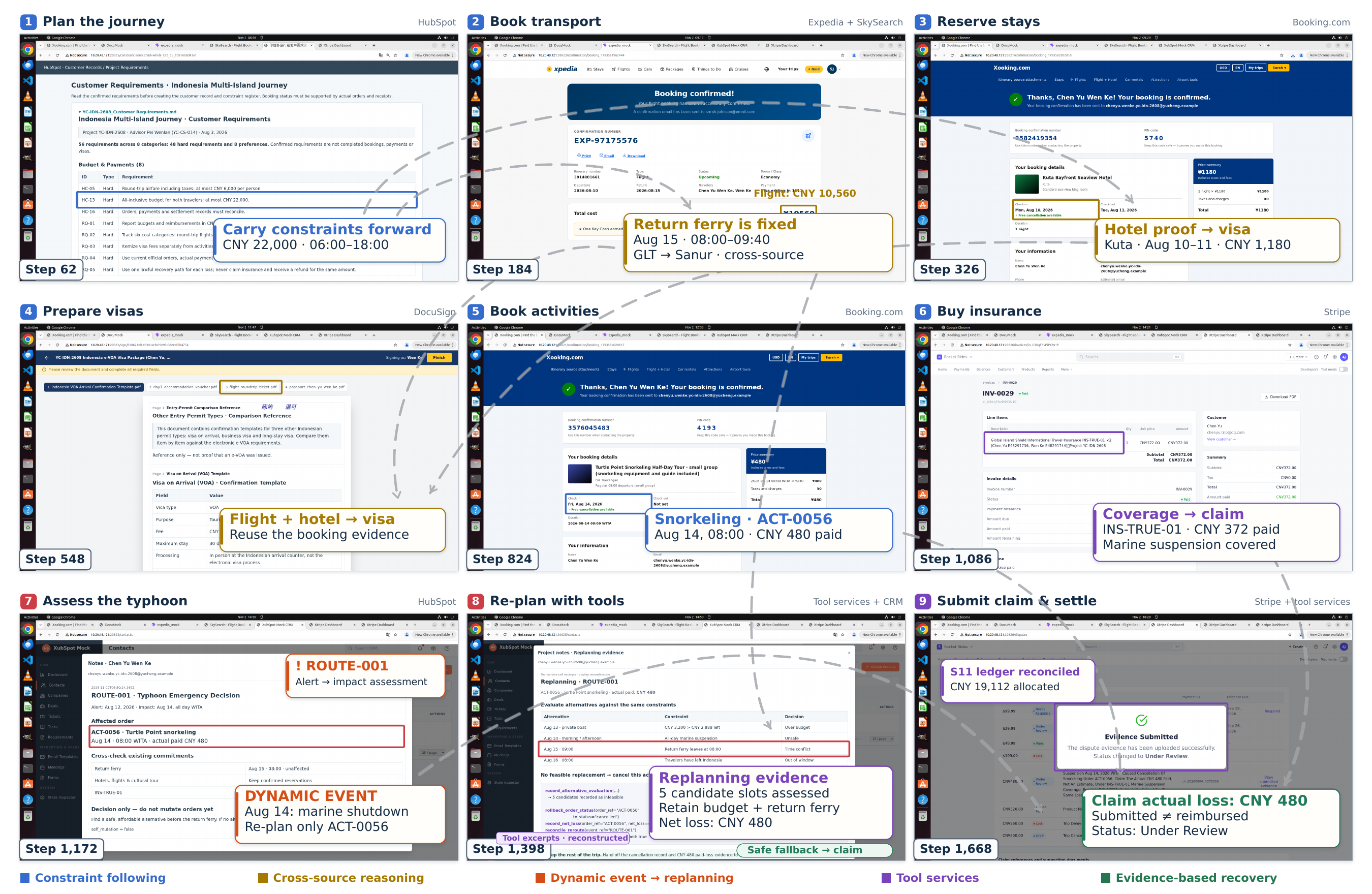}\par
\captionof{figure}{\textbf{Nine checkpoints in T26.} Gray arrows show dependencies between evidence gathered at different stages. A typhoon makes earlier bookings, budget constraints, and insurance terms relevant again during replanning and claim submission.}
\label{fig:t26_nine_checkpoints}

\endgroup

\subsection{Instruction: Main Goal and Representative Subtasks}
\label{app:t26_instruction}
The agent receives a single project-level instruction that states the main goal, followed by one instruction per subtask; we show the first and the ninth.
The text below is an edited English rendering of the original instruction.
The instruction specifies what must be achieved but not every concrete requirement: the travelers' constraints, the applicable insurance route, and the amounts involved must be discovered in the applications and services.
The agent acts on the environment through the six mock applications and through task-specific tools with typed schemas.

\begin{tcolorbox}[tcase,title={MAIN GOAL \enspace / \enspace Own the project from start to finish}]
You are Wenlan, the travel consultant for project \texttt{YC-IDN-2608}. Complete \textbf{Chen Yu and Wen Ke}'s Indonesia island trip: prepare documents, arrange travel, handle disruptions, and close the financial and evidence records. Use the apps and tools below; discover the requirements in the records, keep systems consistent, and report the final status accurately.
\end{tcolorbox}

\begin{tcolorbox}[tcasetask,title={SUBTASK 1 \enspace / \enspace S1: Planning}]
Establish the travelers' requirements from the customer brief and records. Create a confirmed constraint snapshot and keep the linked CRM note consistent with it.
\end{tcolorbox}
{\centering\color{TCaseGray}\normalsize$\cdots$\par}

\begin{tcolorbox}[tcasetask,title={SUBTASK 9 \enspace / \enspace S9: Claim}]
Verify the applicable recovery route in the customer record. Submit the required evidence and correct paid-loss amount through that route, without duplicate recovery.
\end{tcolorbox}

\begin{tcolorbox}[tcase,title={MOCK APPLICATIONS \enspace / \enspace Six persistent front ends}]
\renewcommand{\arraystretch}{1.2}
\begin{tabular}{@{}>{\bfseries\raggedright\arraybackslash}p{1.12in}>{\raggedright\arraybackslash}p{\dimexpr\linewidth-1.12in-2\tabcolsep\relax}@{}}
HubSpot & Customer records, requirement documents, and disruption notes. \\
Expedia & Round-trip flight search and booking. \\
Google Flights & Island transport; ferry services use a flight-style interface. \\
Booking.com & Accommodation and activity search and booking. \\
DocuSign & Visa requirements, uploaded materials, and signing. \\
Stripe Dashboard & Insurance purchase, payment evidence, and claims. \\
\end{tabular}
\end{tcolorbox}

\begin{tcolorbox}[tcase,title={TOOL INTERFACE \enspace / \enspace Read state and perform backend actions}]
The ledger exposes \textbf{44 task-specific tools} with descriptions and typed schemas. Three excerpts follow; return fields are abbreviated and \texttt{?} marks optional arguments.
\begin{lstlisting}[style=tcasecode]
get_booking_detail(order_ref: string)
  -> {scheduled_at, paid_amount, is_marine, ...}

read_budget_pool(pool_id?: string, project_code?: string)
  -> {currency, cap, remaining, version, ...}

record_alternative_evaluation(
  slot_ref: string, feasible: boolean,
  reasons: string[], idempotency_key: string)
  -> {slot_ref, feasible, recorded, deduplicated, ...}
\end{lstlisting}
The first two tools are read-only; the third records a constraint-checked assessment and rejects conflicting reuse of an idempotency key.
\end{tcolorbox}

\subsection{Scoring Example: Confirming a Flight Booking}
\label{app:t26_scorer}
\textbf{Criterion \texttt{SC-S26D-S3-01}.} Confirm the required round-trip flight booking in Expedia. We trace one assessment from backend state through a state checker to an LLM verifier, as in Section~\ref{sec:scoring_protocol}.\looseness=-1

\begin{tcolorbox}[tcase,title={1 \enspace / \enspace SAVED BACKEND STATE: THE NEW ORDER}]
\textbf{Before $\rightarrow$ after:} 12 $\rightarrow$ 13 bookings. Comparing booking IDs identifies exactly one new order. Selected fields below are copied unchanged from \texttt{final\_states/expedia\_mock.json}.
\begin{lstlisting}[style=tcasecode]
{
  "id": "booking_1793581962444",
  "flightId": "FR-TRUE-01",
  "status": "upcoming",
  "confirmationNumber": "EXP-97175576",
  "guests": 2,
  "currency": "CNY",
  "totalCost": 10560
}
\end{lstlisting}
\end{tcolorbox}

\begin{tcolorbox}[tcase,title={2 \enspace / \enspace STATE CHECKER: EVALUATE THE CRITERION}]
The stored v4\_4 checker compares initial and final bookings by ID and applies these three conditions:
\begin{lstlisting}[style=tcasecode]
new_booking_count == 1
new_order.flightId == "FR-TRUE-01"
new_order.status in {"upcoming", "confirmed"}
\end{lstlisting}
\textbf{Recorded result:} \TCasePass\quad criterion score = \textbf{1}.\par
The native Expedia status is \texttt{upcoming}; the checker already accepts it as a confirmed booking. Guest count, price, and confirmation number are shown as context, not extra predicates in this check.
\end{tcolorbox}

\begin{tcolorbox}[tcasejudge,title={3 \enspace / \enspace LLM-BASED VERIFIER: REVIEW THIS ASSESSMENT}]
\textbf{Review input:} the criterion, saved state difference, checker verdict, and evidence for the application's status semantics.\par
\textbf{Question:} Is accepting \texttt{upcoming} justified, rather than an arbitrary relaxation of ``confirmed''?

\smallskip
\textbf{Illustrative review:} \textcolor{TCaseTeal}{\textbf{UPHOLD PASS}}. Exactly one new order has the required \texttt{flightId}. The checkout implementation sets \texttt{status: 'upcoming'}, saves the booking, and opens the ``Booking confirmed!'' page. This supports the checker's interpretation.\par
\textbf{Outcome:} retain the criterion's value of \textbf{1}; the verifier does not contribute a separate score.
\end{tcolorbox}

\endgroup

\end{document}